\documentclass[10pt]{article} 
\usepackage[preprint]{tmlr}

\usepackage{amsmath,amsfonts,bm}

\def\eqref#1{equation~\ref{#1}}

\def\1{\bm{1}}

\DeclareMathAlphabet{\mathsfit}{\encodingdefault}{\sfdefault}{m}{sl}
\SetMathAlphabet{\mathsfit}{bold}{\encodingdefault}{\sfdefault}{bx}{n}

\usepackage{hyperref}
\usepackage{url}
\usepackage{booktabs}
\usepackage{xcolor}
\usepackage{colortbl}
\usepackage{multirow}
\usepackage{array}
\usepackage{graphicx}
\usepackage{makecell}
\usepackage{adjustbox}
\usepackage{amsmath}
\usepackage{amssymb}
\usepackage{tikz}
\usetikzlibrary{positioning,arrows.meta}

\newcommand{\sv}[1]{\textcolor{gray}{#1}}            
\definecolor{ours}{RGB}{226,242,226}                  
\newcommand{\eqnref}[1]{Eq.~(\ref{#1})}
\newcommand{\Lpre}{\mathcal{L}_{\text{pre}}}
\newcommand{\Lref}{\mathcal{L}_{\text{ref}}}
\newcommand{\Ldino}{\mathcal{L}_{\text{DINO}}}
\newcommand{\Libot}{\mathcal{L}_{\text{iBOT}}}
\newcommand{\Lkoleo}{\mathcal{L}_{\text{KoLeo}}}
\newcommand{\Lgram}{\mathcal{L}_{\text{Gram}}}
\newcommand{\wgram}{w_{\text{Gram}}}
\newcommand{\Views}{\mathcal{V}}
\newcommand{\Glob}{\mathcal{G}}

\author{
    \name Ilyass Moummad$^*$ \email ilyass.moummad@inria.fr \\
    \addr Inria, CIRAD, LIRMM, Universit\'e de Montpellier
    \AND
    \name Herv\'e Go\"eau$^*$ \email herve.goeau@cirad.fr \\
    \addr AMAP, Universit\'e de Montpellier, CIRAD, INRAE, IRD
    \AND
    \name Jean-Christophe Lombardo \email jean-christophe.lombardo@inria.fr \\
    \addr Inria, LIRMM, Universit\'e de Montpellier
    \AND
    \name Pierre Bonnet$^{**}$ \email pierre.bonnet@cirad.fr \\
    \addr AMAP, Universit\'e de Montpellier, CIRAD, INRAE, IRD
    \AND
    \name Alexis Joly$^{**}$ \email alexis.joly@inria.fr \\
    \addr Inria, LIRMM, Universit\'e de Montpellier
}

\def\month{MM}  
\def\year{YYYY} 
\def\openreview{\url{https://openreview.net/forum?id=XXXX}} 

\title{Pl@ntDINO: Learning from Crowdsourced Plant Images at Global Scale}

\begin{document}

\maketitle

\begin{center}
$^*$ equal contribution \qquad
$^{**}$ equal supervision
\end{center}

\begin{abstract}
Plant monitoring increasingly relies on images collected by citizens, scientists, and farmers, but annotating these images requires botanical expertise that does not scale. Self-supervised learning (SSL) can exploit such images without labels, yet general-purpose SSL models are trained on web images and capture only part of the fine-grained cues that distinguish plant species, varieties, and disease symptoms.
We introduce Pl@ntDINO, a ViT-L foundation model for plant images obtained by continuing the self-supervised training of DINOv3 on 289 million images from the Pl@ntNet platform: 19 million community-validated observations and 270 million unvalidated identification queries.
We find that long training on this collection improves recognition but degrades dense features, and that the complete DINOv3 recipe, with plant-adapted augmentations, Gram anchoring to the patch similarities of a shorter run, and high-resolution adaptation, restores them.
We evaluate frozen features on 17 datasets spanning species, disease, and variety identification, segmentation, detection, and counting.
Without using any labels, Pl@ntDINO obtains the best average performance across these tasks. On species identification, it achieves higher average performance than both the label-supervised BioCLIP-2 and Pl@ntNet's supervised production model, even though the latter is trained with species labels on the same validated images. Compared with DINOv3, it improves species retrieval by 25 points of mAP, one-shot species recognition by 17 points, and multi-species recognition in vegetation plots by 8 points of F1, and reduces plant counting mean absolute error (MAE) by 17\%.
Our experiments further show that the domain of the pretraining images is decisive for recognition, and that unvalidated identification queries are a valuable source of pretraining images.
We release Pl@ntDINO as a general-purpose backbone for plant identification, biodiversity monitoring, and agriculture.
\end{abstract}

\section{Introduction}
\label{sec:intro}

Monitoring plants is essential to understand biodiversity, track changes in ecosystems, and support agriculture. It increasingly relies on images taken by citizens, researchers, and farmers, which are used to inventory species, map vegetation, and assess crop health. Platforms such as Pl@ntNet \citep{plantnetplatform} and iNaturalist \citep{inaturalistplatform} combine automated identification with community validation to collect and identify such observations at a global scale \citep{crowdsourcebm,plantnet300k}. Extracting reliable information from plant images is nevertheless difficult. Closely related species differ by subtle morphological details; the appearance of a plant changes with its organs, developmental stage, environment, and imaging conditions; disease symptoms vary with their progression; and observations follow a long-tailed distribution over species and diseases.

Deep learning has substantially improved automated plant identification \citep{plantclef2019,plantclef2020,plantclef2021,plantclef2022,plantclef2023,plantclef2024,plantclef2025,plantclef2026}, but supervised models are limited by the cost of annotation: taxonomic labels require botanical expertise, and labels for diseases, varieties, or plant structures are even harder to obtain. Meanwhile, identification platforms accumulate far more images than can be validated. In the collection used in this work, Pl@ntNet identification queries outnumber community-validated observations by more than an order of magnitude. Self-supervised learning (SSL) can exploit such images without labels. Self-distillation methods such as DINOv2 \citep{dinov2} and DINOv3 \citep{dinov3} now produce frozen features that transfer to a wide range of tasks, from image classification to dense prediction. These \emph{foundation models}, however, are trained on web images. In other scientific domains, such as computational pathology and remote sensing, the same recipe applied to domain-specific images yields stronger models \citep{uni,virchow2,dinov3}. For plants, self-supervised models have so far been trained on at most 22M curated images \citep{plantssl}, and the strongest plant foundation models, such as BioCLIP-2 \citep{bioclip2}, rely on taxonomic labels and an image-level objective, a combination that, as we demonstrate, degrades dense feature quality. Curated collections are limited not only in size but also in diversity: they mostly contain well-framed close-ups of a single plant or organ. In contrast, the identification queries submitted by users of identification platforms such as Pl@ntNet reflect real-world imaging conditions, with plants photographed in their environment, at various scales and viewpoints, in cluttered scenes, and often with poor framing or lighting (Figure~\ref{fig:curated}).

Building a label-free foundation model for plants raises several practical questions. How much does the domain of the pretraining data matter compared with web-scale generic data? Must the pretraining images be validated by experts, or can unvalidated identification queries be used? Does rebalancing the pretraining data help? Should the model be trained from scratch or continue from a general-purpose model? And how can dense features be preserved during long domain-specific training, given that DINOv3 reports their degradation during long training at web scale \citep{dinov3}?

\begin{figure}[t]
    \centering
    \includegraphics[width=\linewidth]{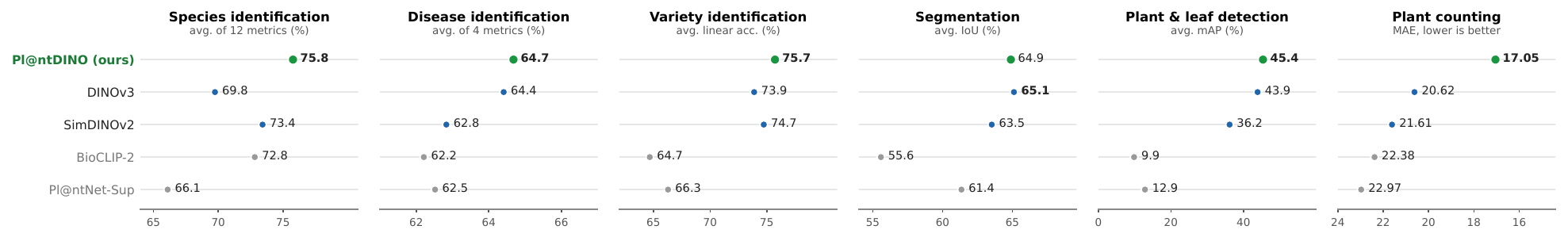}
    \caption{\textbf{Pl@ntDINO compared with existing models}, with frozen features, averaged per task group over our 17-dataset benchmark. Pl@ntDINO, trained without labels, is the best on all task groups except segmentation, where it is on par with DINOv3. Self-supervised models are in blue and green, supervised models in gray; IN21K-Sup and SPROUT, which Pl@ntDINO also outperforms, are omitted for readability.}
    \label{fig:teaser}
\end{figure}

In this work, we answer these questions and introduce \textbf{Pl@ntDINO}, a self-supervised ViT-L/16 obtained by continuing the training of DINOv3 on 289 million images from Pl@ntNet (Figure~\ref{fig:teaser}). We first investigate the effects of the pretraining domain, data rebalancing, and initialization at a controlled scale of roughly one million images, and then continue the training of DINOv3 on two Pl@ntNet collections: 19 million validated observations, and these observations together with 270 million unvalidated identification queries. Long training on the larger collection improves recognition but degrades local features, as DINOv3 observed at web scale. Pl@ntDINO therefore follows the complete three-stage recipe of DINOv3, adapted to plants: continued pretraining with plant-adapted augmentations \citep{plantssl}, Gram anchoring to the patch similarities of a shorter run, and high-resolution adaptation. We evaluate all models with frozen backbones on 17 datasets, covering species identification in standard, few-shot, retrieval, multi-species, and herbarium settings, disease and variety identification, semantic segmentation, plant and leaf detection, and plant counting.

Our contributions are the following:
\begin{itemize}
    \item \textbf{A foundation model for plant images.} Without using any labels, Pl@ntDINO obtains the best average performance across species, disease, and variety identification, segmentation, and detection, and the lowest counting error. On species identification, it outperforms on average all existing models, including the label-supervised BioCLIP-2 and the supervised model of the Pl@ntNet application, which is trained on the same images. We release the model weights.
    \item \textbf{A study of what matters for plant self-supervised learning.} In controlled experiments on about one million images, the domain of the pretraining data is decisive for recognition, and starting from DINOv3 brings only small gains over training from scratch. With hundreds of millions of images, unvalidated identification queries and longer training improve recognition but degrade dense features, which Gram anchoring restores.
    \item \textbf{A broad frozen-feature benchmark} of 17 plant datasets covering global and dense prediction, complemented by a qualitative analysis of patch features that explains the differences between supervised and self-supervised models, and the effect of Gram anchoring.
\end{itemize}

\section{Related Work}
\label{sec:related}

\paragraph{Self-supervised visual representation learning.}
Self-supervised learning (SSL) learns representations from unlabeled images by solving a pretext task defined on the images themselves. Contrastive methods match augmented views of the same image while separating them from other images \citep{simclr,moco}; clustering and self-distillation methods match the predictions of a student network to those of a teacher, without negative pairs \citep{swav,byol,dino}; and masked image modeling reconstructs masked parts of an image, in pixel space \citep{mae} or in a learned latent space \citep{ibot}.
DINOv2 \citep{dinov2} combined the image-level objective of DINO with the patch-level objective of iBOT and trained on 142M curated images, producing frozen features that rival weakly supervised models; this recipe keeps improving with model and data scale \citep{webssl}, and SimDINO \citep{simdino} simplified its objective with a coding-rate regularizer.
DINOv3 \citep{dinov3} scaled self-distillation to a 7B-parameter model trained on 1.7B images. It showed that dense features degrade during long training and introduced \emph{Gram anchoring} to prevent it, followed by a high-resolution adaptation stage; its smaller models are distilled from the 7B model.
A distinctive property of DINO-style models is the quality of their patch features, which are spatially coherent and semantically meaningful \citep{dino,registers,dinov3}, whereas models trained with image-level supervision or image--text alignment often produce noisy dense features \citep{dinov3}. We build on the DINOv3 recipe and study how its representations, including their dense properties, can be specialized to plants.

\paragraph{Pretraining data and continued pretraining.}
SSL can be trained on uncurated images at a very large scale \citep{seer}, but DINOv2 and DINOv3 showed that curating the pretraining data, by retrieving images similar to target datasets or by balancing visual concepts, substantially improves the resulting features \citep{dinov2,curation,dinov3}.
For natural-world images, \citet{inaturalist2021} found that self-supervised features lagged behind supervised ones on fine-grained species recognition, and \citet{cole2022} showed that in-domain pretraining outperforms generic pretraining on datasets of the same size, and that adding images from other domains does not necessarily help. These studies relied on contrastive methods and on at most a few million images.
Rather than training from scratch, initializing from a general-purpose model and continuing pretraining on domain-specific data accelerates convergence and improves downstream performance in both vision \citep{hpt} and language \citep{dontstoppretraining}. In our controlled experiments on one million plant images, this benefit is small.
We revisit these questions for plants with modern self-distillation and at a much larger scale: generic versus plant images, balanced versus imbalanced collections, training from scratch versus continued pretraining, and validated observations versus unvalidated queries, at up to 289M images.

\paragraph{Domain-specific self-supervised foundation models.}
In several scientific domains, self-supervised models trained on domain-specific images have become the standard feature extractors. In computational pathology, UNI \citep{uni} and Virchow2 \citep{virchow2} are trained with DINOv2 on large collections of whole-slide images, sometimes with domain-specific changes to the recipe, and outperform general-purpose models on a wide range of tasks. In remote sensing, DINOv3 trained on satellite imagery outperforms its web-trained counterpart on several geospatial tasks \citep{dinov3}. These works show that the DINO recipe transfers to domains far from web images, and that adapting the data and the recipe to the domain matters. We follow this approach for plant images, including plant-specific augmentations \citep{plantssl}.

\paragraph{Visual representations for plants and biodiversity.}
Automated plant identification has long relied on supervised models trained on observations from citizen-science platforms \citep{plantnetplatform,inaturalistplatform}, and is benchmarked by the annual PlantCLEF challenges \citep{plantclef2019,plantclef2020,plantclef2021,plantclef2022,plantclef2023,plantclef2024,plantclef2025}. Recent PlantCLEF editions provide ViT models initialized with DINOv2 and fine-tuned with labels on 1.4M single-plant images \citep{plantclef2024}, and several works use DINOv2 features for herbarium-to-field transfer \citep{ong2025} or for species recognition in vegetation plots \citep{gustineli2024}.
At a broader taxonomic scope, BioCLIP \citep{bioclip} and BioCLIP-2 \citep{bioclip2} train image--text models with taxonomic labels on up to 214M images of organisms, and BioTrove \citep{arboretum} provides 134.6M curated iNaturalist images paired with taxonomic text. These models learn strong image-level representations of species, but require taxonomic labels for every training image.
Self-supervised approaches for plants have remained at a smaller scale. \citet{plantssl} showed that standard SSL augmentations are harmful for plant images and trained SimDINOv2 models on curated Pl@ntNet images. In agriculture, Agri-FM+ \citep{agrifm} continues the self-supervised pretraining of an ImageNet model on 147K agricultural images, and FoMo4Wheat \citep{fomo4wheat} trains a crop-specific model on 2.5M wheat images. SPROUT \citep{sprout} instead trains a pixel-space diffusion transformer by denoising 2.6M unlabeled open-field crop images, for dense phenotyping tasks.
To our knowledge, Pl@ntDINO is the first self-supervised plant model trained on hundreds of millions of images, including unvalidated identification queries, and the first to be compared with supervised and image--text models on a broad set of global and dense plant tasks.

\section{Self-Supervised Pretraining on Plant Images}
\label{sec:method}

This section describes the self-distillation objective with which all our models are trained (Section~\ref{sec:method-objective}), the augmentations we adapt to plant images (Section~\ref{sec:method-aug}), and the pretraining datasets (Section~\ref{sec:method-data}). The three-stage recipe of Pl@ntDINO is presented with its ablations in Section~\ref{sec:scaling} (Figure~\ref{fig:recipe}).

\subsection{Learning objective}
\label{sec:method-objective}

\begin{figure}[t]
    \centering
    \includegraphics[width=0.9\linewidth]{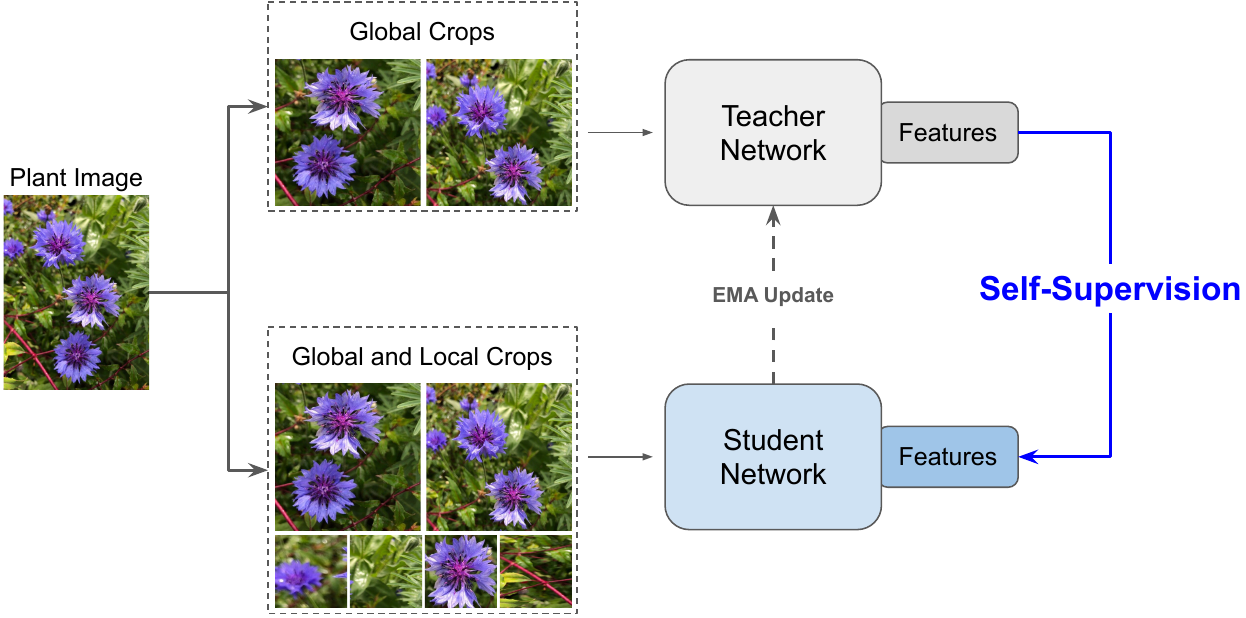}
    \caption{\textbf{Self-distillation.} The student, which sees global and local crops, is trained to match the teacher, which sees global crops only (\eqnref{eq:dino} and \eqnref{eq:ibot}); the teacher is an exponential moving average of the student (\eqnref{eq:ema}). During Gram anchoring, a frozen Gram teacher also constrains the patch similarities of the student (\eqnref{eq:gram}).}
    \label{fig:method-overview}
\end{figure}

\paragraph{Views, student, and teacher.}
From each training image, we sample a set $\Views$ of ten views: two \emph{global} crops, which form the subset $\Glob\subset\Views$, and eight \emph{local} crops that cover small regions at a lower resolution \citep{swav}.
A student network with parameters $\theta$ processes all views, and a teacher network with parameters $\xi$ processes the global crops only (Figure~\ref{fig:method-overview}). Both networks consist of a Vision Transformer backbone \citep{vit} followed by two projection heads, which map the class token and each patch token, respectively, to scores over $K$ learned prototypes.
For a view $v$, we denote by $p_\theta(v)$ the student distribution over the $K$ prototypes for the class token, obtained by a softmax at temperature $\tau_s$, and by $p_\theta^{(n)}(v)$ the distribution for the $n$-th patch token. The teacher targets $q_\xi(v)$ and $q_\xi^{(n)}(v)$ are computed in the same way from the teacher scores, with the softmax replaced by the Sinkhorn--Knopp normalization described below. We write $H(q,p)=-\sum_{k=1}^{K} q_k\log p_k$ for the cross-entropy.
The teacher is not trained by gradient descent: its parameters are an exponential moving average of those of the student,
\begin{equation}
    \xi \leftarrow m\,\xi + (1-m)\,\theta,
    \label{eq:ema}
\end{equation}
where the momentum $m$ is close to one, so that the teacher provides stable targets.

\paragraph{Teacher targets.}
Following DINOv3, the teacher targets are obtained with the Sinkhorn--Knopp (SK) normalization of SwAV \citep{swav}, which prevents collapse by spreading the assignments of a batch over all prototypes. Given the teacher scores $S\in\mathbb{R}^{B\times K}$ of a batch of $B$ tokens, we compute $Q=\exp(S/\tau_t)$, with a teacher temperature $\tau_t$, and alternately normalize its columns and rows for a few iterations,
\begin{equation}
    Q_{bk} \leftarrow Q_{bk}\Big/\textstyle\sum_{b'} Q_{b'k}, \qquad
    Q_{bk} \leftarrow Q_{bk}\Big/\textstyle\sum_{k'} Q_{bk'} .
    \label{eq:sk}
\end{equation}
The rows of the resulting matrix are the targets. SK normalization is applied separately to class-token and patch-token scores.

\paragraph{Image-level objective.}
The DINO loss \citep{dino} trains the student, on every view, to predict the teacher's class-token distribution on each global crop of the same image:
\begin{equation}
    \Ldino = \frac{1}{|\Glob|\,(|\Views|-1)}\sum_{u\in\Glob}\ \sum_{\substack{v\in\Views\\ v\neq u}} H\big(q_\xi(u),\,p_\theta(v)\big).
    \label{eq:dino}
\end{equation}
Since targets come from global crops and predictions also come from local crops, this loss encourages features that are consistent across scales (local-to-global correspondence).

\paragraph{Patch-level objective.}
The iBOT loss \citep{ibot} is a masked prediction objective in the latent space. For each global crop $u$, a random subset $\mathcal{M}_u$ of its patch tokens is replaced by a learnable mask token in the student input $\tilde u$, while the teacher sees the complete crop. The student predicts the teacher's patch distributions at the masked positions:
\begin{equation}
    \Libot = \frac{1}{\sum_{u\in\Glob}|\mathcal{M}_u|}\sum_{u\in\Glob}\ \sum_{n\in\mathcal{M}_u} H\big(q_\xi^{(n)}(u),\,p_\theta^{(n)}(\tilde u)\big).
    \label{eq:ibot}
\end{equation}
This term makes patch features locally informative, which is required for dense tasks such as segmentation, detection, and counting.

\paragraph{Pretraining loss.}
The KoLeo regularizer \citep{koleo} spreads the class-token features $\{c_i\}_{i=1}^{B}$ of a batch uniformly in the embedding space, with $\bar c_i = c_i/\lVert c_i\rVert_2$:
\begin{equation}
    \Lkoleo = -\frac{1}{B}\sum_{i=1}^{B}\log\Big(\min_{j\neq i}\big\lVert \bar c_i-\bar c_j\big\rVert_2\Big).
    \label{eq:koleo}
\end{equation}
The pretraining loss is
\begin{equation}
    \Lpre = \Ldino + \Libot + \lambda\,\Lkoleo, \qquad \lambda=0.1 .
    \label{eq:pre}
\end{equation}

\paragraph{Gram anchoring.}
Gram anchoring \citep{dinov3} regularizes the \emph{similarity structure} of patch features rather than the features themselves. For a global crop $u$ with $N$ patches, let $X_\theta(u)\in\mathbb{R}^{N\times d}$ be the matrix of the $\ell_2$-normalized patch features of the student backbone, and $X_G(u)$ the corresponding matrix produced by a frozen \emph{Gram teacher} with good dense features. The Gram loss matches their patch-to-patch cosine similarities:
\begin{equation}
    \Lgram = \frac{1}{|\Glob|}\sum_{u\in\Glob}\big\lVert X_\theta(u)\,X_\theta(u)^{\top} - X_G(u)\,X_G(u)^{\top} \big\rVert_F^2 .
    \label{eq:gram}
\end{equation}
Since only Gram matrices are compared, the student remains free to change its features, as long as their local similarity structure stays close to that of the Gram teacher. During the refinement stage, the training loss becomes $\Lref = \Lpre + \wgram\,\Lgram$.

\subsection{Plant-adapted data augmentation}
\label{sec:method-aug}

Augmentations define the image changes to which the representation becomes invariant. The default SSL pipelines were designed for object-centric web images, and some of their transformations erase the subtle cues that distinguish plant species. \citet{plantssl} showed that Gaussian blur, grayscale conversion, and solarization are harmful for plant images, whereas posterization and small affine transformations are beneficial. We therefore modify the DINOv3 pipeline accordingly. Each view is obtained by a random resized crop (scale $[0.32,1]$ for global crops and $[0.05,0.32]$ for local crops) with a random horizontal flip, followed by color jittering ($p=0.8$), posterization to 3, 4, or 5 bits ($p=0.5$), and a random affine transformation with a rotation of up to $\pm10^\circ$ and a translation of up to $10\%$ ($p=0.3$). Images are normalized with the channel statistics of our plant collection. Gaussian blur, grayscale conversion, and solarization are removed. All parameters are given in Table~\ref{tab:hparams-aug}.

\subsection{Pretraining data}
\label{sec:method-data}

\begin{table}[t]
\centering
\small
\caption{\textbf{Pretraining datasets.} Labels are never used for training; the label column only indicates curation. Pl@ntNet collections are mixed with ImageNet-1K.}
\label{tab:pretraining-data}
\begin{adjustbox}{max width=\textwidth}
\begin{tabular}{@{}llrcll@{}}
\toprule
\textbf{Dataset} & \textbf{Content} & \textbf{Images} & \textbf{Validated labels} & \textbf{Class balance} & \textbf{Use} \\
\midrule
ImageNet-1K \citep{imagenet} & Generic web images & 1.3M & \checkmark & Balanced & Controlled study \\
iNat21-Plantae \citep{inaturalist2021} & Citizen-science plant photographs & 1.1M & \checkmark & Balanced & Controlled study \\
PlantCLEF2024 \citep{plantclef2024} & Pl@ntNet and GBIF plant images & 1.4M & \checkmark & Imbalanced & Controlled study \\
\midrule
Pl@ntNet-19M & Validated Pl@ntNet observations & 19M & \checkmark & Balanced & Pl@ntDINO: Stages II--III, Gram teacher \\
Pl@ntNet-289M & Pl@ntNet-19M + 270M identification queries & 289M & 7\% & Imbalanced & Pl@ntDINO: Stage I \\
\bottomrule
\end{tabular}
\end{adjustbox}
\end{table}

\begin{figure}[t]
    \centering
    \includegraphics[width=\linewidth]{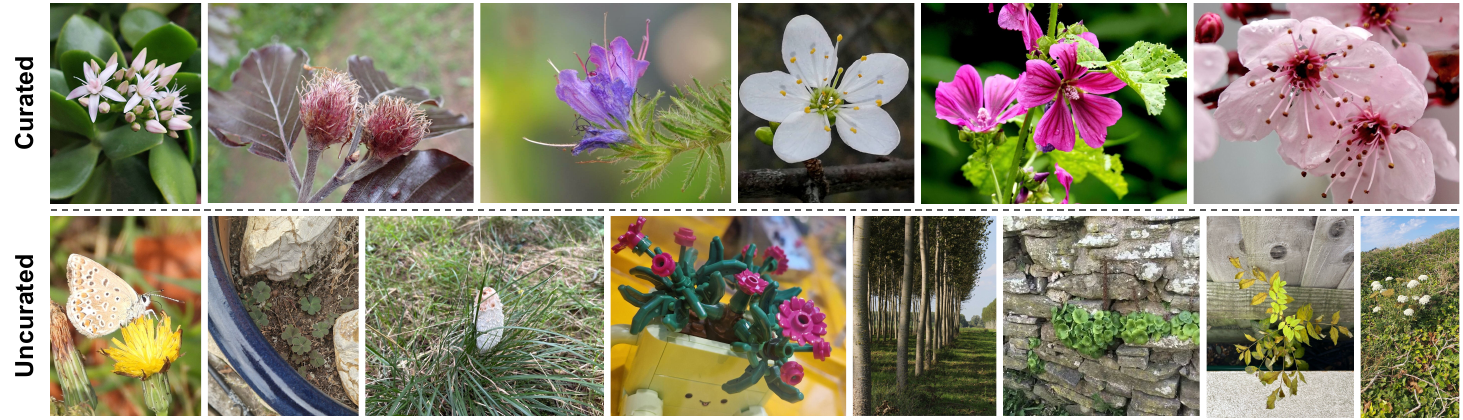}
    \caption{\textbf{Curated images and identification queries.} Top: curated images, as in validated Pl@ntNet observations or iNaturalist, are mostly well-framed close-ups of a single plant or organ. Bottom: unvalidated identification queries, which make up 93\% of Pl@ntNet-289M, are far more diverse, from insects on flowers and artificial plants to plants growing on walls and whole plantations.}
    \label{fig:curated}
\end{figure}

Table~\ref{tab:pretraining-data} lists our pretraining datasets. Three public datasets of about one million images are used in the controlled experiments of Section~\ref{sec:study} and are described there. Pl@ntDINO is trained on data from Pl@ntNet \citep{plantnetplatform}, a collaborative plant identification platform comprising two distinct types of image (Figure~\ref{fig:curated}).

\paragraph{Pl@ntNet-19M: validated observations.}
This collection contains about 19 million images of observations whose species identification has been validated by the community. Registered users share observations and propose identifications, which are aggregated by an expertise-weighted vote rather than a simple majority \citep{plantnetplatform}. The resulting observations are reliable and cover 85{,}155 species, but they represent only a small fraction of the images received by the platform.

\paragraph{Pl@ntNet-289M: adding identification queries.}
This collection adds about 270 million images submitted to Pl@ntNet as identification queries. These queries are not necessarily part of a shared observation and have no validated identification. They cover a much broader range of photographic conditions, geographic contexts, plant organs, and user intents, but may also contain irrelevant content, such as non-plant images, artificial representations of plants, or photographs of unrelated objects. Importantly, these queries come from the same image distribution encountered by the Pl@ntNet identification system in production, including poorly framed or blurred photographs, cluttered backgrounds, and challenging lighting conditions. Pretraining on such images may therefore improve the robustness of the learned representations to real-world imaging conditions. No filtering beyond that of the platform is applied: our goal is to test whether the diversity of this large pool of images outweighs its noise for self-supervised learning.

\paragraph{Mixture.}
Both collections are mixed with ImageNet-1K \citep{imagenet} to retain generic visual knowledge, which is useful, for instance, to reject non-plant images (Appendix~\ref{app:additional}). For Pl@ntNet-289M, we sample training images from ImageNet-1K, validated observations, and identification queries with probabilities 0.1, 0.3, and 0.6, respectively, so that queries are the main source of images while validated observations keep a substantial weight. For brevity, the names of the collections count only Pl@ntNet images and omit ImageNet-1K: with it, Pl@ntNet-19M and Pl@ntNet-289M contain about 20M and 290M images in total.

\section{Evaluation Protocol}
\label{sec:evaluation}

\begin{figure}[t]
    \centering
    \includegraphics[width=0.85\linewidth]{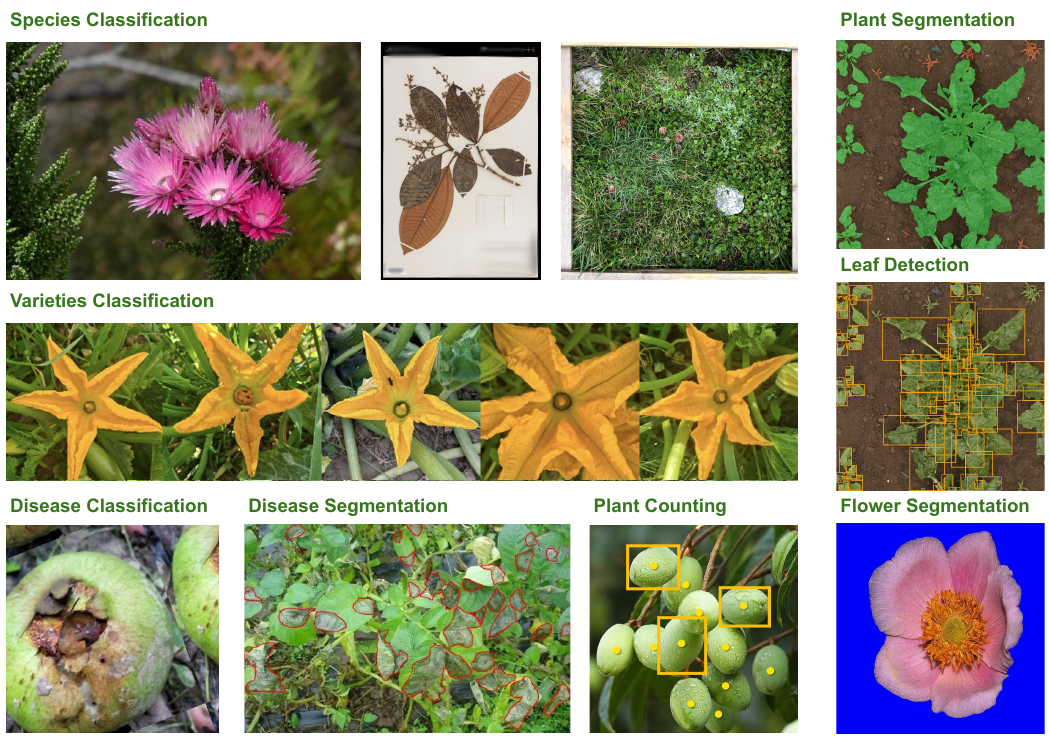}
    \caption{\textbf{Examples from the evaluation benchmark}: species identification from field photographs, herbarium sheets, and vegetation plots; variety identification from multi-image observations; disease classification and segmentation; exemplar-guided plant counting; crop/weed segmentation and leaf detection in UAV images; and flower segmentation. Datasets are listed in Table~\ref{tab:evaluation-datasets}.}
    \label{fig:eval-tasks}
\end{figure}

We evaluate all models with \emph{frozen} backbones, so that the evaluation measures the quality of the representations rather than the capacity of task-specific fine-tuning. Our benchmark comprises 17 datasets grouped into four applications (Figure~\ref{fig:eval-tasks} and Table~\ref{tab:evaluation-datasets}).

\begin{table*}[t]
\scriptsize
\setlength{\tabcolsep}{3pt}
\renewcommand{\arraystretch}{0.95}
\caption{\textbf{Evaluation datasets and protocols.}
$^\dagger$\,Plantae subset.
$^\ddagger$\,Observation-disjoint validation split built from the training set.
$^\S$\,Scored per observation.
$^\P$\,3,186 test images in 638 observations.
$^\|$\,2,105 plot images in 160 transects.
$^\circ$\,Official validation split (test labels are hidden).
Meta-Album datasets use their Mini versions (40 images per class). Retrieval uses the training set as database and the validation set as queries.}
\label{tab:evaluation-datasets}
\begin{adjustbox}{max width=\textwidth}
\begin{tabular}{@{}lllrrrrl@{}}
\toprule
\textbf{Application} & \textbf{Dataset} & \textbf{Protocol} &
\multicolumn{3}{c}{\textbf{Images}} & \textbf{Classes} & \textbf{Metric}\\
\cmidrule(lr){4-6}
& & & Train & Val & Test & &\\
\midrule
\multirow{7}{*}{\makecell[l]{Species\\identification}}
& iNaturalist 2018$^\dagger$ \citep{inaturalist2018} & Linear, 20-NN, retrieval & 118,800 & 8,751 & -- & 2,917 & Top-1, mAP@all\\
& iNaturalist 2021$^\dagger$ \citep{inaturalist2021} & Linear, 20-NN, retrieval & 1,148,702 & 42,710 & -- & 4,271 & Top-1, mAP@all\\
& PlantNet Mini \citep{metaalbum} & Few-shot & \multicolumn{3}{c}{1,000 total} & 25 & 1/5-shot Top-1\\
& Medicinal Leaf Mini \citep{metaalbum} & Few-shot & \multicolumn{3}{c}{1,000 total} & 25 & 1/5-shot Top-1\\
& PlantCLEF2025 \citep{plantclef2025} & Linear, multi-label & 1,308,899 & 51,194 & 2,105 & 7,806 & Transect F1$^\|$\\
& Herbarium 2019$^\circ$ \citep{herbarium19} & Linear & 34,225 & 2,679 & -- & 683 & Top-1\\
& PlantCLEF2020 \citep{plantclef2020} & Linear & 327,058 & -- & 3,186 & 1,000 & MRR$^\P$\\
\midrule
\multirow{2}{*}{\makecell[l]{Disease\\identification}}
& Deep-Plant-Disease \citep{deepplantdisease} & Linear, 20-NN & 198,711 & -- & 49,867 & 175 & Top-1\\
& PlantDoc Mini \citep{metaalbum} & Few-shot & \multicolumn{3}{c}{1,080 total} & 27 & 1/5-shot Top-1\\
\midrule
\multirow{3}{*}{\makecell[l]{Variety\\identification}}
& Banana \citep{variety} & Linear, 20-NN & 4,748 & 1,348 & 697 & 87 & Top-1$^\S$\\
& Grapevine$^\ddagger$ \citep{variety} & Linear, 20-NN & 1,567 & 443 & 34 & 34 & Top-1$^\S$\\
& Market Garden \citep{variety} & Linear, 20-NN & 3,425 & 936 & 780 & 22 & Top-1$^\S$\\
\midrule
\multirow{6}{*}{\makecell[l]{Dense\\prediction}}
& Oilseed rape \citep{oilseedrape} & Linear segmentation & 464 & 116 & -- & 2 & Foreground IoU\\
& PlantSeg \citep{plantseg} & Linear segmentation & 7,916 & 1,247 & 2,295 & 116 & mIoU\\
& Oxford Flowers 102 \citep{flowers} & Linear segmentation & 1,020 & 1,020 & 6,149 & 2 & Foreground IoU\\
& PhenoBench$^\circ$ (Segment.) \citep{phenobench} & Linear segmentation & 1,407 & 772 & -- & 3 & mIoU\\
& PhenoBench$^\circ$ (Detect.) \citep{phenobench} & Faster R-CNN head & 1,407 & 772 & -- & 2 / 1 & mAP, AP50, AP75\\
& TPC-268 (Counting) \citep{tpc268} & LOCA head, 3-shot & 7,000 & 1,000 & 2,000 & 268 & MAE, RMSE, $R^2$\\
\bottomrule
\end{tabular}
\end{adjustbox}
\end{table*}

\subsection{Tasks and datasets}
\label{sec:eval-tasks}

\paragraph{Species identification.}
Recognizing the species in a photograph is the core task of plant identification platforms and biodiversity monitoring. It is a fine-grained problem: many species look alike, their appearance varies across organs, phenological stages, and viewpoints, and observations are long-tailed. We evaluate it in five settings.
(i)~\emph{Standard classification} on the Plantae subsets of iNaturalist 2018 and 2021 \citep{inaturalist2018,inaturalist2021}, which contain citizen-science photographs with research-grade labels.
(ii)~\emph{Few-shot classification}, as needed for rare species, on the PlantNet and Medicinal Leaf datasets of Meta-Album \citep{metaalbum}, following BioCLIP \citep{bioclip}.
(iii)~\emph{Retrieval} of images of the same species as a query photograph, for instance to verify an identification, on the Plantae subsets of iNaturalist 2018 and 2021. Retrieval uses the embedding space directly, without any training.
(iv)~\emph{Multi-species recognition in vegetation plots} on PlantCLEF2025 \citep{plantclef2025}, whose data are also used in PlantCLEF2026 \citep{plantclef2026}. Ecological surveys photograph vegetation plots from above, and must list all the species they contain. A classifier is trained on photographs of individual plants, with one species label per image, and must predict the set of species present in each high-resolution plot image, without any plot-level supervision. This multi-label task requires recognizing small and partly occluded plants in cluttered scenes.
(v)~\emph{Herbarium specimens}. Herbaria hold millions of expert-identified specimens, particularly for tropical floras where field photographs are scarce, yet pressed, dried specimens differ markedly in appearance from living plants in our pretraining data. Herbarium 2019 \citep{herbarium19} contains specimens of 683 Melastomataceae species with a strongly imbalanced distribution, and measures how well features capture the morphology of dried specimens. PlantCLEF2020 \citep{plantclef2020} adds a domain shift: on the flora of the Guiana Shield, the training set is dominated by herbarium sheets with few field photographs, whereas the test set contains only field photographs.

\paragraph{Disease identification.}
Plant diseases cause major crop losses, and image-based diagnosis supports precision agriculture. This task tests whether features learned mostly from healthy plants capture localized symptoms such as lesions, discoloration, and texture changes. We use Deep-Plant-Disease \citep{deepplantdisease}, a large benchmark that aggregates several disease datasets over many crops, and the field images of PlantDoc from Meta-Album \citep{metaalbum}. We exclude the PlantVillage dataset from the main evaluation because of its strong capture biases \citep{noyan2022}; its results are reported in Appendix~\ref{app:additional}.

\paragraph{Variety identification.}
Many agronomically important distinctions lie below the species level. Varieties of banana or grapevine differ in yield, resistance, and market value, yet their visual differences are subtle even for experts \citep{variety}. This ultra-fine-grained task tests generalization to a finer taxonomic granularity. We use the banana, grapevine, and market-garden benchmarks of \citet{variety}, in which each observation comprises several images of the same plant.

\paragraph{Dense prediction.}
Dense tasks test whether patch features retain spatially precise information.
\emph{Segmentation} is a prerequisite for measuring traits, separating crops from weeds, or quantifying the diseased area to estimate severity. We evaluate binary disease segmentation on Oilseed rape \citep{oilseedrape}, multi-class disease segmentation in the wild on PlantSeg \citep{plantseg}, flower segmentation on Oxford Flowers 102 \citep{flowers}, and crop/weed/soil segmentation of high-resolution UAV images of sugar beet fields on PhenoBench \citep{phenobench}.
\emph{Detection} of individual plants and leaves is needed for precision weeding and plant-level phenotyping; we use the plant (crop and weed) and crop-leaf detection tasks of PhenoBench.
\emph{Counting} plants and organs underpins yield estimation and ecological monitoring; we use TPC-268 \citep{tpc268}, a taxonomy-aware benchmark for class-agnostic counting, in which three exemplar boxes indicate the objects to count in each image.

\subsection{Protocols}
\label{sec:eval-protocols}

All backbones are frozen. For classification, we train a linear classifier on the features (linear probing), and use 20-nearest-neighbor (20-NN) classification, which requires no training and measures whether images of the same class are close in the embedding space. Few-shot classification uses SimpleShot \citep{simpleshot} in the 1-shot and 5-shot settings, averaged over five samplings of the support set. Retrieval ranks the database by cosine similarity and reports mAP@all. For variety identification, class probabilities are averaged over the images of an observation; for PlantCLEF2020, we report the mean reciprocal rank (MRR) per observation, as in the challenge.
On PlantCLEF2025, a linear classifier trained on single-plant images is applied to each plot image with two protocols. \emph{Tiled inference}, the official PlantCLEF2026 baseline, applies the classifier to overlapping tiles of the plot image and aggregates the top-2 predictions of each tile above a confidence of 0.1 into a species set; it tests whether features recognize small plants within a large scene. \emph{Full-image inference} applies the same rule to a single prediction on the resized plot image; it tests whether one global representation captures the species composition of the scene. Plot images are grouped into transects, and we report the transect-averaged sample F1 score.
For segmentation, we train a linear layer on the patch features and report foreground IoU for binary tasks and mIoU otherwise, together with pixel-level precision and recall. For detection, we train a Faster R-CNN head \citep{fasterrcnn} on the frozen features and report COCO-style mAP over IoU thresholds from 0.50 to 0.95, AP50, and AP75, ignoring partially visible instances as in the official benchmark. For counting, we train a LOCA head \citep{loca}, which matches the exemplars against the feature map of the image, and report MAE, RMSE, and $R^2$. Further details are given in Appendix~\ref{app:eval}.

\subsection{Compared models}
\label{sec:eval-models}

\begin{table}[t]
\centering
\small
\caption{\textbf{Compared models.} Supervised models (gray) serve as references. Pl@ntNet-Sup is the production model of the Pl@ntNet application, trained with species labels on the images of Pl@ntNet-19M. DINOv3 is the initialization of Pl@ntDINO.}
\label{tab:models}
\begin{adjustbox}{max width=\textwidth}
\begin{tabular}{@{}llllr@{}}
\toprule
\textbf{Model} & \textbf{Architecture} & \textbf{Training data} & \textbf{Labels} & \textbf{Images} \\
\midrule
\sv{Pl@ntNet-Sup} \citep{plantnetplatform} & \sv{ViT-B/14} & \sv{Pl@ntNet-19M (from DINOv2)} & \sv{Species} & \sv{19M} \\
\sv{IN21K-Sup} \citep{vit} & \sv{ViT-L/32} & \sv{ImageNet-21K} & \sv{Classes} & \sv{14M} \\
\sv{BioCLIP-2} \citep{bioclip2} & \sv{ViT-L/14} & \sv{TreeOfLife-200M (from CLIP)} & \sv{Taxonomic text} & \sv{214M} \\
\midrule
SPROUT \citep{sprout} & UDiT-L (diffusion) & MCD-2.6M (crop fields) & None & 2.6M \\
SimDINOv2 \citep{plantssl} & ViT-L/16 & Pl@ntNet-22M + ImageNet-1K & None & 22M + 1.3M \\
DINOv3 \citep{dinov3} & ViT-L/16 & LVD-1689M (distilled from ViT-7B) & None & 1.7B \\
\rowcolor{ours}\textbf{Pl@ntDINO} (ours) & ViT-L/16 & Pl@ntNet-289M + ImageNet-1K & None & 289M + 1.3M \\
\bottomrule
\end{tabular}
\end{adjustbox}
\end{table}

We compare Pl@ntDINO with six models (Table~\ref{tab:models}). The three supervised references are the production model of the Pl@ntNet application (\textbf{Pl@ntNet-Sup}), a ViT-B/14 initialized from DINOv2 and fine-tuned with species labels on the images of Pl@ntNet-19M; the original ViT-L/32 trained with labels on ImageNet-21K (\textbf{IN21K-Sup}) \citep{vit}; and \textbf{BioCLIP-2} \citep{bioclip2}, a ViT-L/14 initialized from CLIP and trained with taxonomic labels on 214M images of organisms through a contrastive image--text objective. The self-supervised models are \textbf{SimDINOv2}, a ViT-L/16 trained by \citet{plantssl} with plant-adapted augmentations on 22M validated Pl@ntNet images (similar to Pl@ntNet-19M but less balanced across species) and ImageNet-1K; and the general-purpose \textbf{DINOv3} ViT-L/16 \citep{dinov3}, distilled from a Gram-anchored and high-resolution-adapted 7B model, which is also our initialization. Finally, \textbf{SPROUT} \citep{sprout} is a 361M-parameter pixel-space diffusion transformer (UDiT-L) pretrained by denoising 2.6M unlabeled open-field crop images for plant phenotyping; since it is trained without labels, we group it with the self-supervised models.
BioCLIP-2 is trained with labels on iNaturalist images that include the training images of our iNaturalist benchmarks; we mark its iNaturalist results with $\dagger$ and exclude it from retrieval, for which these images form the database.
In the comparison tables of Section~\ref{sec:comparison}, supervised models are shown in gray; among self-supervised models, the best result is in \textbf{bold} and the second best is \underline{underlined}.

\section{What Matters for Self-Supervised Pretraining on Plant Images?}
\label{sec:study}

Before training on hundreds of millions of images, we study three questions in a controlled setting of about one million images, where several models can be trained: does the domain of the pretraining images matter (Section~\ref{sec:study-domain}), does rebalancing them help (Section~\ref{sec:study-rebalancing}), and should training start from a general-purpose model rather than from scratch (Section~\ref{sec:study-init})? Each experiment varies a single factor. The models of this section are not used to build Pl@ntDINO, whose training is studied in Section~\ref{sec:scaling}.

\paragraph{Setup.}
We train ViT-L/16 models for 125k iterations with the objective of Section~\ref{sec:method-objective} and the ImageNet-scale configuration of the official DINOv3 repository. Unless stated otherwise, training starts from a random initialization (\emph{from scratch}). We use three datasets of similar size (Table~\ref{tab:pretraining-data}). ImageNet-1K \citep{imagenet} contains generic, object-centric images. iNat21-Plantae, the plant subset of iNaturalist 2021 \citep{inaturalist2021}, contains research-grade observations, balanced across species. PlantCLEF2024 \citep{plantclef2024} covers 7,800 species of southwestern Europe with images from Pl@ntNet, supplemented with trusted images from GBIF \citep{gbifplatform}, and is strongly imbalanced across species.

\paragraph{Reported scores.}
To compare training choices at a glance, the tables of this section and of Section~\ref{sec:scaling} summarize the benchmark of Section~\ref{sec:evaluation} by task group; the per-benchmark effects are analyzed in Section~\ref{sec:comparison} and in Appendix~\ref{app:additional}. \emph{Species}, \emph{Disease}, and \emph{Variety} are the average scores of species, disease, and variety identification, computed over the columns of Tables~\ref{tab:species} and~\ref{tab:disease-variety} (linear accuracy only for varieties). \emph{Segm.}\ is the mean IoU over the four segmentation datasets, \emph{Det.}\ the mean of plant and leaf detection mAP on PhenoBench, and \emph{Count.}\ the counting MAE on TPC-268 (lower is better). Per-dataset results are given in Appendix~\ref{app:additional} (Tables~\ref{tab:medium-scale} and~\ref{tab:large-scale}).

\subsection{Does the domain of the pretraining images matter?}
\label{sec:study-domain}

\begin{table}[t]
\centering
\caption{\textbf{Does the domain of the pretraining images matter?} ViT-L/16 models trained from scratch for 125k iterations. Task-group averages as defined in Section~\ref{sec:study}.
$^\ddagger$\,The pretraining images include the training images of the iNaturalist benchmarks.
$^\S$\,About 29\% of TPC-268 images come from PlantCLEF.}
\label{tab:study-domain}
\footnotesize
\setlength{\tabcolsep}{4pt}
\begin{tabular}{@{}llcccccc@{}}
\toprule
& & \multicolumn{3}{c}{Classification} & \multicolumn{3}{c}{Dense prediction} \\
\cmidrule(lr){3-5} \cmidrule(l){6-8}
Pretraining data & Domain & Species & Disease & Variety & Segm. & Det. & Count.\,$\downarrow$ \\
\midrule
ImageNet-1K & Generic & 46.2 & 55.4 & 57.5 & 62.0 & 33.1 & 26.72 \\
iNat21-Plantae & Plants & 69.5$^\ddagger$ & 61.0 & 62.8 & 62.4 & 37.1 & 17.39 \\
PlantCLEF2024 & Plants & 68.0 & 60.8 & 62.2 & 63.1 & 38.1 & 19.17$^\S$ \\
\bottomrule
\end{tabular}
\end{table}

Table~\ref{tab:study-domain} compares models trained from scratch on generic images (ImageNet-1K) and on plant images (iNat21-Plantae and PlantCLEF2024).

\paragraph{Plant images are decisive for recognition.}
Compared with ImageNet-1K, pretraining on plant images improves species identification by 22 to 23 points, and disease and variety identification by about 5 points each. This gain is not explained by the overlap between iNat21-Plantae and the iNaturalist benchmarks, since PlantCLEF2024, which does not overlap with them, yields a similar gain. Plant images also improve detection by 4 to 5 points of mAP, and reduce the counting MAE from 26.72 to 17.39--19.17.

\paragraph{Segmentation depends little on the domain.}
Segmentation IoU varies by at most 1.1 points across the three datasets: spatially coherent features emerge from DINO-style training regardless of the image domain.

\subsection{Does data rebalancing help?}
\label{sec:study-rebalancing}

\begin{table}[t]
\centering
\caption{\textbf{Does data rebalancing help?} $k$-NN Top-1 accuracy (\%) on iNat21-Plantae of ViT-L/16 models trained from scratch for 125k iterations on iNat21-Plantae, with uniform sampling (mean of two runs, which differ by at most 0.5 points), on balanced subsets selected by hierarchical $k$-means \citep{curation}, or with BITS weighting \citep{bits} at a maximum weight ratio $r$.}
\label{tab:study-rebalancing}
\footnotesize
\setlength{\tabcolsep}{3.5pt}
\begin{tabular}{@{}lrcccc@{}}
\toprule
Rebalancing & Images & 10-NN & 20-NN & 100-NN & 200-NN \\
\midrule
None (uniform sampling) & 1.1M & 86.41 & 86.41 & 85.27 & 84.46 \\
\midrule
Hierarchical $k$-means & 800k & 79.37 & 79.71 & 78.88 & 78.17 \\
Hierarchical $k$-means & 500k & 56.71 & 58.14 & 59.67 & 59.85 \\
\midrule
BITS weighting, $r=2$ & 1.1M & 86.10 & 86.08 & 85.06 & 84.21 \\
BITS weighting, $r=10$ & 1.1M & 85.36 & 85.41 & 84.28 & 83.54 \\
BITS weighting, $r=30$ & 1.1M & 83.44 & 83.73 & 82.68 & 81.93 \\
BITS weighting, $r=50$ & 1.1M & 82.55 & 82.80 & 82.14 & 81.40 \\
BITS weighting, $r=100$ & 1.1M & 80.59 & 81.04 & 80.14 & 79.34 \\
\bottomrule
\end{tabular}
\end{table}

Data rebalancing selects or reweights pretraining images to balance visual concepts, and improves self-supervised learning on large pools of uncurated web images \citep{dinov2,curation}. As a preliminary exploration, we apply two such methods to iNat21-Plantae, and evaluate the resulting models with $k$-NN classification on iNat21-Plantae (Table~\ref{tab:study-rebalancing}). First, following \citet{curation}, we cluster image embeddings with two-level hierarchical $k$-means and sample balanced subsets of 800k and 500k images from the clusters. Second, we use the binary codes learned by BITS \citep{bits}, a self-supervised method that maps each image to a binary code, as hash keys: images with identical codes form a bucket $h$ of $n(h)$ images. Each image $i$ is sampled with a probability proportional to $w_i = 1/n(h_i)$, which gives the same probability mass to every bucket, and the weights are clipped to at most $r$ times the smallest weight. The ratio $r$ thus controls the strength of the rebalancing, from uniform sampling over images ($r=1$) to uniform sampling over buckets.
Neither method improves over uniform sampling of all images, and accuracy decreases as rebalancing becomes more aggressive. With hierarchical $k$-means, 20-NN accuracy drops from 86.4\% with all images to 79.7\% and 58.1\% with the 800k and 500k subsets, which also contain fewer images. With BITS weighting, it drops from 86.1\% to 81.0\% as $r$ increases from 2 to 100. A plausible explanation is that concept-balancing methods remove or down-weight images from dense regions of the embedding space. In a fine-grained domain, these regions contain many similar-looking species, whose distinctions are precisely what the model must learn. We plan to extend this exploration to the hundreds of millions of identification queries of Pl@ntNet in future work.

\subsection{Should training start from a general-purpose model?}
\label{sec:study-init}

\begin{table}[t]
\centering
\caption{\textbf{Should training start from a general-purpose model?} ViT-L/16 models trained on iNat21-Plantae for 125k iterations, from scratch or from DINOv3. Task-group averages as defined in Section~\ref{sec:study}.}
\label{tab:study-init}
\footnotesize
\setlength{\tabcolsep}{4pt}
\begin{tabular}{@{}lllcccccc@{}}
\toprule
& & & \multicolumn{3}{c}{Classification} & \multicolumn{3}{c}{Dense prediction} \\
\cmidrule(lr){4-6} \cmidrule(l){7-9}
Pretraining data & Init. & Iter. & Species & Disease & Variety & Segm. & Det. & Count.\,$\downarrow$ \\
\midrule
iNat21-Plantae & Random & 125k & 69.5 & 61.0 & 62.8 & 62.4 & 37.1 & 17.39 \\
iNat21-Plantae & DINOv3 & 125k & 69.9 & 60.3 & 63.1 & 61.9 & 38.6 & 18.06 \\
\bottomrule
\end{tabular}
\end{table}

To isolate the effect of initialization, we train two models on iNat21-Plantae with the same configuration and schedule: one from scratch, and one initialized from the DINOv3 ViT-L/16 (Table~\ref{tab:study-init}).

\paragraph{Starting from DINOv3 brings small gains at this scale.}
The model initialized from DINOv3 is slightly better than the model trained from scratch on the iNaturalist benchmarks, whose images belong to the pretraining set: by 0.4 to 1.0 points on all four linear and 20-NN metrics (Table~\ref{tab:medium-scale}), including 0.9 points of 20-NN accuracy on iNat21-Plantae (87.48\% vs.\ 86.59\%), about twice the difference between two runs trained from scratch (Table~\ref{tab:study-rebalancing}). It is also 1.4 points of mAP better on detection. On the other benchmarks, the two models are equivalent: they differ by at most 0.6 points on each classification task group and on segmentation, and the model trained from scratch is slightly better on counting.

\paragraph{Improving over DINOv3 requires larger plant collections.}
At this scale, continued pretraining from DINOv3 thus ends close to training from scratch. In contrast, our large-scale runs, which continue from DINOv3 on far larger and more diverse plant collections, improve over DINOv3 on classification, mainly through species identification (+5.1 to +6.6 points; Section~\ref{sec:scale-queries}).

\paragraph{Summary.}
At the scale of one million images, plant images are decisive for plant recognition, automatic rebalancing does not help, and starting from DINOv3 brings only small gains. These observations motivate Pl@ntDINO: continued pretraining of DINOv3 on hundreds of millions of plant images, including unvalidated identification queries.

\section{Pl@ntDINO: Scaling to Hundreds of Millions of Plant Images}
\label{sec:scaling}

We now train on the Pl@ntNet collections (Section~\ref{sec:method-data}), starting from DINOv3. We first present the three-stage recipe of Pl@ntDINO (Section~\ref{sec:method-recipe}), and then justify its two main choices: using unvalidated identification queries (Section~\ref{sec:scale-queries}), and anchoring patch similarities before high-resolution adaptation (Section~\ref{sec:scale-gram}). All models of this section are continued from DINOv3, and their pretraining data are mixed with ImageNet-1K.

\subsection{Training recipe}
\label{sec:method-recipe}

\begin{figure}[t]
\centering
\begin{tikzpicture}[
    font=\scriptsize,
    node distance=4mm and 3.5mm,
    box/.style={draw=#1!65!black, fill=#1!10, rounded corners=3pt, align=center, minimum height=16mm, text width=30mm, inner sep=2pt},
    arr/.style={-{Stealth[length=2mm]}, thick, draw=black!65},
]
\node[box=gray, text width=17mm] (init) {\textbf{DINOv3}\\[1pt] ViT-L/16\\ LVD-1689M};
\node[box=blue, right=of init] (s1) {\textbf{Stage I}\\ Continued pretraining\\[2pt] Pl@ntNet-289M\\ 1M it.\ $\cdot$ 256\,px\\[1pt] $\Lpre$};
\node[box=orange, right=of s1] (s2) {\textbf{Stage II}\\ Gram anchoring\\[2pt] Pl@ntNet-19M\\ 200k it.\ $\cdot$ 256\,px\\[1pt] $\Lpre+\wgram\Lgram$};
\node[box=red, right=of s2] (s3) {\textbf{Stage III}\\ High-res.\ adaptation\\[2pt] Pl@ntNet-19M\\ 30k it.\ $\cdot$ 512--768\,px\\[1pt] $\Lpre$};
\node[box=green, text width=18mm, right=of s3] (out) {\textbf{Pl@ntDINO}\\[1pt] ViT-L/16};
\node[box=gray, dashed, below=5mm of s1, minimum height=8mm, text width=36mm] (gt) {Stage I on Pl@ntNet-19M\\ 200k it.\ $\cdot$ 256\,px};
\draw[arr] (init) -- (s1);
\draw[arr] (s1) -- (s2);
\draw[arr] (s2) -- (s3);
\draw[arr] (s3) -- (out);
\draw[arr, dashed] (init.south) |- (gt.west);
\draw[arr, dashed] (gt.east) -| node[pos=0.72, right] {initial Gram teacher} (s2.south);
\end{tikzpicture}
\caption{\textbf{Training recipe of Pl@ntDINO.} Starting from DINOv3, Stage I continues pretraining on all Pl@ntNet images, Stage II restores dense features with Gram anchoring, using a Gram teacher initialized from a shorter run on validated observations, and Stage III adapts the model to high-resolution images. All stages mix ImageNet-1K into the pretraining data.}
\label{fig:recipe}
\end{figure}
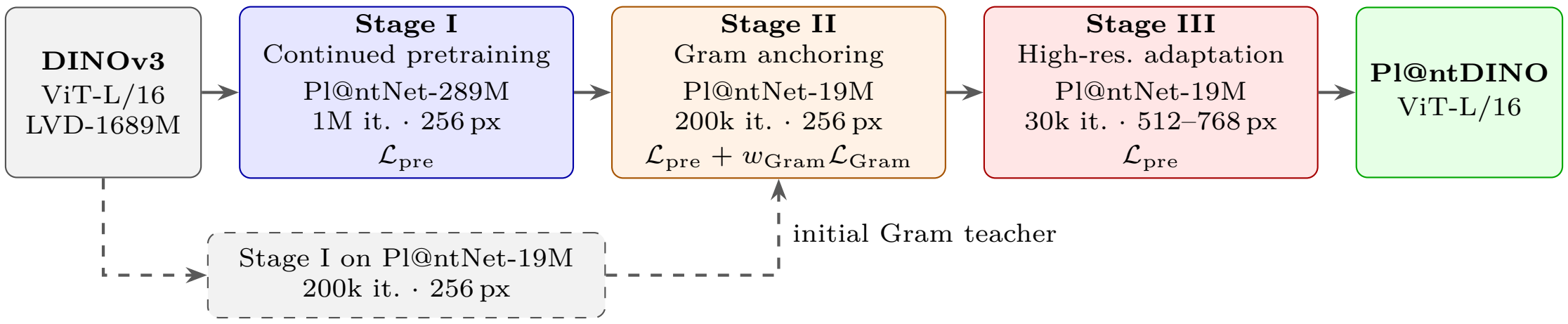

Pl@ntDINO follows the three-stage recipe of DINOv3 \citep{dinov3}: pretraining, Gram anchoring, and high-resolution adaptation (Figure~\ref{fig:recipe}). Unlike DINOv3, which trains its largest model from scratch and distills it into smaller ones, we train a ViT-L directly, starting from the released DINOv3 ViT-L/16. All hyperparameters are given in Appendix~\ref{app:implementation}.

\paragraph{Stage I: continued pretraining.}
We initialize the student and the teacher with the DINOv3 ViT-L/16 distilled on LVD-1689M \citep{dinov3}, and train them with $\Lpre$ (\eqnref{eq:pre}) on Pl@ntNet-289M for 1M iterations with a batch size of 2048, using two global crops of $256\times256$ pixels and eight local crops of $112\times112$ pixels per image. As in DINOv2, the learning rate, weight decay, teacher momentum, and teacher temperature follow warmup and cosine schedules.
Starting from DINOv3 lets the model build on the representations it learned from 1.7B web images.

\paragraph{Stage II: Gram anchoring.}
Long pretraining on Pl@ntNet-289M improves recognition but degrades the local consistency of patch features (Section~\ref{sec:scale-queries}, Figure~\ref{fig:patch-sim}). We therefore refine the model with $\Lref=\Lpre+\wgram\Lgram$ (\eqnref{eq:gram}) for 200k iterations on Pl@ntNet-19M, with constant hyperparameters. The Gram teacher must have good dense features. DINOv3 uses an earlier checkpoint of the same run; we instead use the model obtained by Stage I on Pl@ntNet-19M for 200k iterations, which shares the initialization and the recipe of the main run but is trained five times shorter and has more consistent local features (Section~\ref{sec:scale-queries}). Following DINOv3, the Gram teacher is then replaced by the current EMA teacher every 10k iterations, three times. It processes the global crops at twice the resolution of the student ($512\times512$ pixels), without color distortions, and its patch features are resized to the student's patch grid by bicubic interpolation, which yields smoother and more detailed similarity maps. The Gram weight $\wgram$ increases linearly from 0 to 2 during the first 1k iterations.

\paragraph{Stage III: high-resolution adaptation.}
A final stage of 30k iterations adapts the features to large images, such as vegetation plots, herbarium sheets, or UAV images. At each iteration, the global and local crop sizes are sampled among $(512,112)$, $(768,112)$, $(768,168)$, $(768,224)$, and $(768,336)$ pixels, with probabilities 0.3, 0.3, 0.3, 0.05, and 0.05. This stage starts from the teacher of Stage II, uses $\Lpre$ without the Gram loss, a lower learning rate, and a constant teacher momentum, and is performed on Pl@ntNet-19M.

\subsection{Do unvalidated identification queries help?}
\label{sec:scale-queries}

\begin{table}[t]
\centering
\caption{\textbf{Do unvalidated identification queries help?} Continued pretraining from DINOv3 on validated observations only (Pl@ntNet-19M) or with identification queries (Pl@ntNet-289M), before (I) and after (I+III) high-resolution adaptation. Task-group averages as defined in Section~\ref{sec:study}. Bold: best of each pair.}
\label{tab:queries}
\footnotesize
\setlength{\tabcolsep}{4pt}
\begin{adjustbox}{max width=\textwidth}
\begin{tabular}{@{}lllcccccc@{}}
\toprule
& & & \multicolumn{3}{c}{Classification} & \multicolumn{3}{c}{Dense prediction} \\
\cmidrule(lr){4-6} \cmidrule(l){7-9}
Pretraining data & Iter. & Stages & Species & Disease & Variety & Segm. & Det. & Count.\,$\downarrow$ \\
\midrule
\textit{DINOv3 (reference)} & \textit{--} & \textit{--} & 69.8 & 64.4 & 73.9 & 65.1 & 43.9 & 20.62 \\
\midrule
Pl@ntNet-19M & 200k & I & 74.8 & \textbf{65.7} & 72.0 & \textbf{64.0} & 41.9 & \textbf{20.33} \\
Pl@ntNet-289M & 1M & I & \textbf{75.1} & 65.4 & \textbf{74.5} & \textbf{64.0} & \textbf{42.2} & 21.61 \\
\midrule
Pl@ntNet-19M & 200k & I+III & 75.4 & 64.3 & \textbf{74.5} & \textbf{63.3} & 44.2 & 21.60 \\
Pl@ntNet-289M & 1M & I+III & \textbf{76.4} & \textbf{64.7} & 73.9 & 62.9 & \textbf{44.7} & \textbf{18.32} \\
\bottomrule
\end{tabular}
\end{adjustbox}
\end{table}

We name each large-scale model by its pretraining collection and the stages it went through (Figure~\ref{fig:recipe}). For instance, Pl@ntNet-289M (I+III) is trained on Pl@ntNet-289M with Stages I and III, without Gram anchoring; we call it \emph{Pl@ntDINO w/o Gram} in our figures. Pl@ntDINO is Pl@ntNet-289M (I+II+III).

Table~\ref{tab:queries} compares continued pretraining on validated observations only (Pl@ntNet-19M, 200k iterations) and with identification queries (Pl@ntNet-289M, 1M iterations), each without and with high-resolution adaptation. Since the queries were added together with a five times longer schedule, this comparison measures their joint effect.

\paragraph{Queries and longer training improve recognition, especially beyond close-up photographs.}
All four models improve species identification over DINOv3 by 5.1 to 6.6 points. Compared with the models trained on Pl@ntNet-19M, those trained on Pl@ntNet-289M further improve species identification (+0.3 points after Stage I and +1.0 after Stage III), detection (+0.3 and +0.5 points of mAP), and, after Stage I, variety identification (+2.5 points). Per-dataset results (Table~\ref{tab:large-scale}) show that the clearest gains are on images that differ most from the close-up photographs of validated observations: herbarium specimens (+1.6 and +3.0 points on Herbarium 2019, and +2.3 and +6.5 points of MRR on herbarium-to-field transfer, after Stages I and III respectively) and complete vegetation plots (+3.5 and +2.8 points of full-image multi-species F1). Retrieval also improves, by 2.1 to 2.9 points of mAP@all. These gains match the broader diversity of identification queries (Figure~\ref{fig:curated}). This diversity may also make the model more robust to the real-world imaging conditions of identification platforms; since no public benchmark reproduces this distribution, we leave this evaluation to future work (Section~\ref{sec:conclusion}).

\paragraph{Queries and longer training degrade local features.}
The models trained on Pl@ntNet-289M have worse local features than those trained on Pl@ntNet-19M: their segmentation IoU is equal after Stage I and 0.4 points lower after Stage III, and per-dataset results (Table~\ref{tab:large-scale}) reveal larger local degradations. Tiled multi-species F1 drops from 25.63\% to 20.66\% after Stage I, and PhenoBench mIoU from 79.44\% to 77.63\% after Stage III. After Stage III, disease masks on Oilseed rape also become over-segmented: the predicted diseased area is 14\% larger than the annotated one, with a precision of 61.91\%, whereas it is only 5\% larger, with a precision of 64.38\%, for Pl@ntNet-19M (I+III). This mirrors the degradation of dense features during long training reported by \citet{dinov3}, and is visible in the patch similarities of Pl@ntDINO w/o Gram (Figure~\ref{fig:patch-sim}).

\subsection{Restoring dense features with Gram anchoring}
\label{sec:scale-gram}

\begin{table}[t]
\centering
\caption{\textbf{Gram anchoring and high-resolution adaptation.} Pl@ntNet-289M (I) followed by Gram anchoring (II), high-resolution adaptation (III), or both, with DINOv3 and the initial Gram teacher as references. Task-group averages as defined in Section~\ref{sec:study}. Bold: best among the Pl@ntNet-289M models.}
\label{tab:gram}
\footnotesize
\setlength{\tabcolsep}{4pt}
\begin{adjustbox}{max width=\textwidth}
\begin{tabular}{@{}llcccccc@{}}
\toprule
& & \multicolumn{3}{c}{Classification} & \multicolumn{3}{c}{Dense prediction} \\
\cmidrule(lr){3-5} \cmidrule(l){6-8}
Model & Stages & Species & Disease & Variety & Segm. & Det. & Count.\,$\downarrow$ \\
\midrule
\textit{DINOv3 (reference)} & \textit{--} & 69.8 & 64.4 & 73.9 & 65.1 & 43.9 & 20.62 \\
\textit{Gram teacher: Pl@ntNet-19M} & \textit{I} & 74.8 & 65.7 & 72.0 & 64.0 & 41.9 & 20.33 \\
\midrule
Pl@ntNet-289M & I & 75.1 & \textbf{65.4} & 74.5 & 64.0 & 42.2 & 21.61 \\
Pl@ntNet-289M & I+II & 75.6 & 65.3 & 70.9 & \textbf{65.2} & 41.7 & 17.54 \\
Pl@ntNet-289M (Pl@ntDINO w/o Gram) & I+III & \textbf{76.4} & 64.7 & 73.9 & 62.9 & 44.7 & 18.32 \\
\rowcolor{ours}Pl@ntNet-289M (\textbf{Pl@ntDINO}) & I+II+III & 75.8 & 64.7 & \textbf{75.7} & 64.9 & \textbf{45.4} & \textbf{17.05} \\
\bottomrule
\end{tabular}
\end{adjustbox}
\end{table}

\paragraph{Gram anchoring restores dense features.}
Table~\ref{tab:gram} starts from Pl@ntNet-289M (I) and adds Gram anchoring (II), high-resolution adaptation (III), or both. Gram anchoring, with the Gram teacher initialized from Pl@ntNet-19M (I), restores the local features: from Pl@ntNet-289M (I) to Pl@ntNet-289M (I+II), it improves average segmentation IoU by 1.2 points, to the best average of all models (65.2, vs.\ 65.1 for DINOv3), counting MAE from 21.61 to 17.54, and, on the per-dataset results (Table~\ref{tab:large-scale}), tiled multi-species F1 by 14.9 points (from 20.66\% to 35.58\%, the best result of all models). On Oilseed rape, it matches DINOv3 (51.76\% IoU) and restores calibrated masks: the predicted-to-annotated area ratio decreases from 1.07 to 1.01, and the precision increases from 65.18\% to 67.82\%. The refined model even surpasses its initial Gram teacher on segmentation (65.2 vs.\ 64.0): Gram anchoring transfers the local structure of the teacher while preserving the knowledge acquired during the longer training.
The main costs are on the two benchmarks that benefited most from identification queries, which are not used in Stage II: full-image multi-species recognition ($-6.5$ points of F1) and herbarium-to-field transfer ($-2.8$ points of MRR). Variety identification also decreases, by 3.6 points that correspond to a handful of observations on the small Grapevine and Market Garden test sets.

\paragraph{Gram anchoring before high-resolution adaptation yields the most versatile model.}
When applied directly after Stage I (from I to I+III), high-resolution adaptation trades close-up tasks for scene-level tasks. On Pl@ntNet-19M and Pl@ntNet-289M respectively, it improves species identification ($+0.6$ and $+1.3$ points) and detection ($+2.3$ and $+2.5$ points of mAP), but reduces disease identification ($-1.4$ and $-0.7$ points) and segmentation ($-0.8$ and $-1.1$ points of IoU; Tables~\ref{tab:queries} and~\ref{tab:large-scale}). When applied after Gram anchoring (from I+II to I+II+III), this trade-off almost vanishes: high-resolution adaptation improves detection by 3.7 points of mAP and variety identification by 4.8 points, reduces the counting MAE from 17.54 to 17.05, and slightly improves species identification, while segmentation and disease identification decrease by only 0.3 and 0.6 points. The complete recipe thus yields the best variety identification (75.7), detection mAP (45.4), and counting MAE (17.05) of all our models, stays within 0.6 points of the best variant on species identification, and is on par with DINOv3 on segmentation (64.9 vs.\ 65.1). We release this model as Pl@ntDINO.

\section{Comparison with Existing Models}
\label{sec:comparison}

We now compare Pl@ntDINO with existing supervised and self-supervised models on each application.

\subsection{Species identification}
\label{sec:results-species}

\begin{table}[t]
\centering
\caption{\textbf{Species identification} (\%). iNaturalist (Plantae): 20-NN and linear-probing Top-1. Few-shot: SimpleShot Top-1, mean of five samplings. Multi-species: transect F1 on PlantCLEF2025 vegetation plots, with tiled or full-image inference. Herbarium: Top-1 on Herbarium 2019 specimens, and MRR on PlantCLEF2020, from herbarium sheets to field photographs. Avg.: mean of the 12 columns. $^\dagger$\,Trained with labels on the iNaturalist training images.}
\label{tab:species}
\begin{adjustbox}{max width=\textwidth}
\begin{tabular}{@{}lccccccccccccc@{}}
\toprule
& \multicolumn{4}{c}{iNaturalist} & \multicolumn{4}{c}{Few-shot} & \multicolumn{2}{c}{Multi-species} & \multicolumn{2}{c}{Herbarium} & \\
\cmidrule(lr){2-5} \cmidrule(lr){6-9} \cmidrule(lr){10-11} \cmidrule(lr){12-13}
& \multicolumn{2}{c}{20-NN} & \multicolumn{2}{c}{Linear} & \multicolumn{2}{c}{PlantNet} & \multicolumn{2}{c}{Med.\ Leaf} & \multicolumn{2}{c}{Transect F1} & Specimens & $\to$\,Field & \\
\cmidrule(lr){2-3} \cmidrule(lr){4-5} \cmidrule(lr){6-7} \cmidrule(lr){8-9} \cmidrule(lr){10-11}
Model & iNat18 & iNat21 & iNat18 & iNat21 & 1-shot & 5-shot & 1-shot & 5-shot & Tiled & Full & Top-1 & MRR & Avg. \\
\midrule
\multicolumn{14}{@{}l}{\sv{\textit{Supervised (reference)}}} \\
\sv{Pl@ntNet-Sup} & \sv{74.36} & \sv{82.21} & \sv{84.32} & \sv{87.40} & \sv{67.45} & \sv{85.53} & \sv{94.42} & \sv{99.70} & \sv{12.05} & \sv{11.00} & \sv{77.49} & \sv{17.21} & \sv{66.10} \\
\sv{IN21K-Sup} & \sv{36.22} & \sv{42.67} & \sv{44.93} & \sv{47.55} & \sv{60.31} & \sv{76.21} & \sv{76.08} & \sv{93.49} & \sv{4.53} & \sv{0.39} & \sv{47.59} & \sv{2.02} & \sv{44.33} \\
\sv{BioCLIP-2} & \sv{87.13$^\dagger$} & \sv{91.46$^\dagger$} & \sv{91.77$^\dagger$} & \sv{92.80$^\dagger$} & \sv{83.16} & \sv{94.86} & \sv{90.17} & \sv{98.10} & \sv{8.97} & \sv{14.44} & \sv{83.95} & \sv{36.99} & \sv{72.82} \\
\midrule
\multicolumn{14}{@{}l}{\textit{Self-supervised}} \\
SPROUT & 9.82 & 7.98 & 21.25 & 22.08 & 14.30 & 24.96 & 66.79 & 83.31 & 0.06 & 0.00 & 50.06 & 0.48 & 25.09 \\
SimDINOv2 & \underline{82.93} & \underline{89.10} & \underline{91.18} & \underline{92.24} & \underline{86.99} & \textbf{93.69} & \underline{98.22} & 99.57 & 12.69 & \underline{19.05} & \textbf{84.10} & \textbf{31.23} & \underline{73.42} \\
DINOv3 & 74.89 & 83.46 & 85.99 & 88.26 & 73.19 & 87.66 & 95.75 & \underline{99.82} & \underline{24.38} & 17.20 & 79.25 & 27.18 & 69.75 \\
\rowcolor{ours}\textbf{Pl@ntDINO} (ours) & \textbf{85.20} & \textbf{89.50} & \textbf{91.35} & \textbf{92.68} & \textbf{89.85} & \underline{93.51} & \textbf{98.30} & \textbf{99.93} & \textbf{32.16} & \textbf{22.27} & \underline{83.91} & \underline{30.54} & \textbf{75.77} \\
\bottomrule
\end{tabular}
\end{adjustbox}
\end{table}

\begin{table}[t]
\centering
\caption{\textbf{Species retrieval} (mAP@all, \%), with validation images as queries and training images as database. BioCLIP-2 is excluded, as it was trained on the database images.}
\label{tab:retrieval}
\footnotesize
\setlength{\tabcolsep}{6pt}
\begin{tabular}{@{}lcc@{}}
\toprule
Model & iNat18 & iNat21 \\
\midrule
\multicolumn{3}{@{}l}{\sv{\textit{Supervised (reference)}}} \\
\sv{Pl@ntNet-Sup} & \sv{39.40} & \sv{31.98} \\
\sv{IN21K-Sup} & \sv{16.40} & \sv{12.45} \\
\midrule
\multicolumn{3}{@{}l}{\textit{Self-supervised}} \\
SPROUT & 1.40 & 0.22 \\
SimDINOv2 & \underline{65.17} & \underline{59.07} \\
DINOv3 & 42.70 & 35.75 \\
\rowcolor{ours}\textbf{Pl@ntDINO} (ours) & \textbf{68.22} & \textbf{61.36} \\
\bottomrule
\end{tabular}
\end{table}

Table~\ref{tab:species} reports species identification in all settings, and Table~\ref{tab:retrieval} species retrieval.

\paragraph{Overall.}
Pl@ntDINO obtains the best average of all models (75.77), including those trained with labels. It is ahead of SimDINOv2 (73.42), of the label-supervised BioCLIP-2 (72.82), of its DINOv3 initialization (69.75), and, by almost 10 points, of Pl@ntNet-Sup (66.10), which was trained with species labels on the same validated images. Pl@ntDINO is the best self-supervised model in nine of the twelve columns, and the second best in the other three. SPROUT, designed for dense phenotyping, performs poorly on all species benchmarks (25.09 on average): its denoising features do not separate species with linear or nearest-neighbor classifiers.

\paragraph{Standard and few-shot classification.}
Continued pretraining substantially improves the general-purpose model on iNaturalist: compared with DINOv3, Pl@ntDINO gains 5.4 and 4.4 points of linear accuracy on iNat18 and iNat21, and 10.3 and 6.0 points with 20-NN, and it outperforms SimDINOv2 on all four metrics. The largest gains appear when few labels are available: on PlantNet, Pl@ntDINO reaches 89.85\% in the 1-shot setting, 16.7 points above DINOv3 and 2.9 points above SimDINOv2. Medicinal Leaf is close to saturation, with all self-supervised models above 99.5\% in the 5-shot setting; Pl@ntDINO is the best in both settings.

\paragraph{Retrieval.}
Continued pretraining has an even larger effect on retrieval, which uses the embedding space directly (Table~\ref{tab:retrieval}). Pl@ntDINO obtains the best results on both datasets (68.22\% and 61.36\% mAP@all), 25.5 and 25.6 points above DINOv3 and 3.1 and 2.3 points above SimDINOv2. Thus, although DINOv3 features contain enough information to classify plant species linearly, images of the same species are not close to each other in its embedding space; plant pretraining reorganizes this space so that species become directly retrievable. Supervised models perform poorly (at most 39.40\%), since features trained for a classification layer do not necessarily support similarity search, and SPROUT fails at this task (below 1.5\%).

\paragraph{Multi-species recognition in vegetation plots.}
This multi-label task shows the largest differences between models, and Pl@ntDINO is the best with both inference protocols. With tiled inference, it reaches 32.16\% transect F1, 7.8 points above DINOv3 and more than twice the score of SimDINOv2 and of all supervised models. With full-image inference, it reaches 22.27\%, 5.1 points above DINOv3 and 3.2 points above SimDINOv2.
The two protocols favor different properties. Models with informative patch features benefit from tiling: DINOv3 drops from 24.38\% to 17.20\% without it. Conversely, models known for strong image-level representations improve when they see the whole scene, such as SimDINOv2 (from 12.69\% to 19.05\%) and BioCLIP-2 (from 8.97\% to 14.44\%). Pl@ntDINO is the only model that performs well with both protocols, which indicates that it combines informative patch features with a strong global representation.

\paragraph{Herbarium specimens.}
On Herbarium 2019, Pl@ntDINO reaches 83.91\% Top-1 accuracy, 4.7 points above DINOv3 and on par with BioCLIP-2 (83.95\%) and SimDINOv2 (84.10\%). On herbarium-to-field transfer, it reaches 30.54\% MRR, 3.4 points above DINOv3 but 0.7 points behind SimDINOv2. Both benchmarks benefit most from identification queries (Section~\ref{sec:scale-queries}): our variant without Gram anchoring, Pl@ntDINO w/o Gram, reaches 84.70\% and 34.53\% on them, the best results of all self-supervised models (Table~\ref{tab:large-scale}).

\paragraph{Comparison with supervised models.}
BioCLIP-2 remains slightly ahead on iNaturalist classification, by 0.1 to 0.4 points with linear probing and about 2 points with 20-NN, but its training data include the iNaturalist training images with their labels. Without this advantage, Pl@ntDINO outperforms BioCLIP-2 in 1-shot classification (+6.7 points on PlantNet, +8.1 on Medicinal Leaf) and in multi-species recognition (32.16\% vs.\ 8.97\% with tiling, 22.27\% vs.\ 14.44\% on full images), matches it on Herbarium 2019, and is behind only on herbarium-to-field transfer.

\subsection{Disease and variety identification}
\label{sec:results-disease}

\begin{table}[t]
\centering
\caption{\textbf{Disease and variety identification} (Top-1, \%). Disease: 20-NN and linear probing on Deep-Plant-Disease (DPD), and SimpleShot on PlantDoc (mean of five samplings); Avg.: mean of the four columns. Variety: observation-level accuracy on Banana (B), Grapevine (G), and Market Garden (M); Avg.: mean linear accuracy. One test observation weighs 2.9 points on Grapevine and 1.8 points on Market Garden.}
\label{tab:disease-variety}
\footnotesize
\setlength{\tabcolsep}{3.5pt}
\begin{adjustbox}{max width=\textwidth}
\begin{tabular}{@{}lccccc@{\hspace{10pt}}ccccccc@{}}
\toprule
& \multicolumn{5}{c}{Disease identification} & \multicolumn{7}{c}{Variety identification} \\
\cmidrule(lr){2-6} \cmidrule(l){7-13}
& \multicolumn{2}{c}{DPD} & \multicolumn{2}{c}{PlantDoc} & & \multicolumn{3}{c}{20-NN} & \multicolumn{4}{c}{Linear} \\
\cmidrule(lr){2-3} \cmidrule(lr){4-5} \cmidrule(lr){7-9} \cmidrule(l){10-13}
Model & 20-NN & Linear & 1-shot & 5-shot & Avg. & B & G & M & B & G & M & Avg. \\
\midrule
\multicolumn{13}{@{}l}{\sv{\textit{Supervised (reference)}}} \\
\sv{Pl@ntNet-Sup} & \sv{77.47} & \sv{79.59} & \sv{37.13} & \sv{55.87} & \sv{62.52} & \sv{56.24} & \sv{23.53} & \sv{64.91} & \sv{75.18} & \sv{50.00} & \sv{73.68} & \sv{66.29} \\
\sv{IN21K-Sup} & \sv{74.12} & \sv{74.04} & \sv{33.16} & \sv{49.67} & \sv{57.75} & \sv{35.44} & \sv{11.76} & \sv{54.39} & \sv{56.24} & \sv{26.47} & \sv{66.67} & \sv{49.79} \\
\sv{BioCLIP-2} & \sv{75.79} & \sv{79.62} & \sv{37.68} & \sv{55.75} & \sv{62.21} & \sv{52.08} & \sv{20.59} & \sv{63.16} & \sv{72.74} & \sv{44.12} & \sv{77.19} & \sv{64.68} \\
\midrule
\multicolumn{13}{@{}l}{\textit{Self-supervised}} \\
SPROUT & 66.99 & 70.10 & 12.54 & 18.92 & 42.14 & 19.37 & 0.00 & 47.37 & 38.45 & 8.82 & 63.16 & 36.81 \\
SimDINOv2 & 75.81 & 79.39 & 41.22 & 54.90 & 62.83 & \textbf{58.39} & \underline{32.35} & \underline{64.91} & \textbf{79.91} & 70.59 & \textbf{73.68} & \underline{74.73} \\
DINOv3 & \textbf{77.14} & \underline{79.76} & \underline{42.43} & \textbf{58.29} & \underline{64.41} & \underline{54.52} & 23.53 & \textbf{68.42} & 76.18 & \underline{73.53} & \underline{71.93} & 73.88 \\
\rowcolor{ours}\textbf{Pl@ntDINO} (ours) & \underline{75.82} & \textbf{80.04} & \textbf{45.70} & \underline{57.16} & \textbf{64.68} & \textbf{58.39} & \textbf{44.12} & 63.16 & \underline{79.34} & \textbf{79.41} & 68.42 & \textbf{75.72} \\
\bottomrule
\end{tabular}
\end{adjustbox}
\end{table}

\paragraph{Disease identification.}
Pl@ntDINO obtains the best disease average (64.68), ahead of DINOv3 (64.41), SimDINOv2 (62.83), and the best supervised model (62.52; Table~\ref{tab:disease-variety}). Its main advantage is on the field images of PlantDoc, where it improves 1-shot accuracy by 3.3 points over DINOv3 and by 8.0 points over the best supervised model. On Deep-Plant-Disease, all plant-pretrained models lie within about one point of each other: Pl@ntDINO obtains the best linear accuracy (80.04\%), and DINOv3 the best 20-NN accuracy. This benchmark is less sensitive to the pretraining data than species identification. Our variants without high-resolution adaptation are slightly better on this task (Table~\ref{tab:large-scale}), as disease images are mostly close-ups of leaves.

\paragraph{Variety identification.}
Variety identification requires distinctions finer than the species level of our pretraining data. With linear probing, Pl@ntDINO obtains the best accuracy on Grapevine (79.41\%, 5.9 points above DINOv3), is 0.6 points behind SimDINOv2 on Banana, and is behind both on Market Garden (68.42\%), by two to three observations. Its average linear accuracy over the three crops (75.72\%) is the best of all models (Table~\ref{tab:disease-variety}), including its variants (Table~\ref{tab:gram}). It also obtains the best 20-NN accuracy on Grapevine (44.12\%) and on Banana (58.39\%, on par with SimDINOv2). The 20-NN accuracies are much lower than the linear ones, which shows that variety information is present in the features but is not the dominant factor of similarity between images. Pl@ntDINO outperforms all supervised models on Banana and Grapevine, by more than 29 points on Grapevine (79.41\% vs.\ 50.00\% for Pl@ntNet-Sup), whereas BioCLIP-2 is the best on Market Garden. Label-free objectives thus appear to preserve visual details that training with species labels discards as irrelevant. Given the small size of the Grapevine and Market Garden test sets, differences of a few points should not be over-interpreted.

\subsection{Dense prediction}
\label{sec:results-dense}

\begin{table}[t]
\centering
\caption{\textbf{Dense prediction} (\%, except counting). Segmentation with a linear head: foreground IoU for Oilseed rape and Flowers 102, mIoU for PlantSeg and PhenoBench. Detection on PhenoBench with a Faster R-CNN head. Counting on TPC-268 (3-shot) with a LOCA head. Further metrics are given in Appendix~\ref{app:additional}.}
\label{tab:dense}
\footnotesize
\setlength{\tabcolsep}{3.5pt}
\begin{adjustbox}{max width=\textwidth}
\begin{tabular}{@{}lcccc@{\hspace{8pt}}cccc@{\hspace{8pt}}cc@{}}
\toprule
& \multicolumn{4}{c}{Segmentation} & \multicolumn{4}{c}{Detection (PhenoBench)} & \multicolumn{2}{c}{Counting} \\
\cmidrule(lr){2-5} \cmidrule(lr){6-9} \cmidrule(l){10-11}
& & & & & \multicolumn{2}{c}{Plants} & \multicolumn{2}{c}{Leaves} & \multicolumn{2}{c}{TPC-268} \\
\cmidrule(lr){6-7} \cmidrule(lr){8-9} \cmidrule(l){10-11}
Model & Oilseed & PlantSeg & Flowers & PhenoBench & mAP & AP75 & mAP & AP75 & MAE\,$\downarrow$ & $R^2$\,$\uparrow$ \\
\midrule
\multicolumn{11}{@{}l}{\sv{\textit{Supervised (reference)}}} \\
\sv{Pl@ntNet-Sup} & \sv{45.21} & \sv{41.30} & \sv{81.29} & \sv{77.61} & \sv{19.14} & \sv{20.54} & \sv{6.56} & \sv{3.23} & \sv{22.97} & \sv{0.58} \\
\sv{IN21K-Sup} & \sv{35.46} & \sv{33.87} & \sv{72.87} & \sv{67.16} & \sv{26.74} & \sv{26.69} & \sv{19.59} & \sv{12.76} & \sv{28.30} & \sv{0.51} \\
\sv{BioCLIP-2} & \sv{42.22} & \sv{31.16} & \sv{76.13} & \sv{72.80} & \sv{16.09} & \sv{17.16} & \sv{3.61} & \sv{1.02} & \sv{22.38} & \sv{0.67} \\
\midrule
\multicolumn{11}{@{}l}{\textit{Self-supervised}} \\
SPROUT & 43.18 & 8.51 & 78.80 & 72.98 & 41.04 & 43.45 & 35.15 & 35.49 & \underline{19.32} & \underline{0.71} \\
SimDINOv2 & 50.75 & 42.62 & 81.73 & 78.97 & 39.25 & 39.32 & 33.09 & 30.77 & 21.61 & 0.67 \\
DINOv3 & \textbf{51.76} & \textbf{45.25} & \underline{82.96} & \underline{80.45} & \underline{46.95} & \underline{49.05} & \underline{40.80} & \underline{43.42} & 20.62 & 0.67 \\
\rowcolor{ours}\textbf{Pl@ntDINO} (ours) & \underline{50.97} & \underline{43.73} & \textbf{83.72} & \textbf{81.13} & \textbf{48.25} & \textbf{51.70} & \textbf{42.48} & \textbf{46.86} & \textbf{17.05} & \textbf{0.79} \\
\bottomrule
\end{tabular}
\end{adjustbox}
\end{table}

Table~\ref{tab:dense} reports segmentation, detection, and counting. DINO-style self-supervised models are far ahead of the supervised ones on all dense tasks, consistent with the fact that supervised and image--text models are trained only through a global image representation, whereas DINO-style models also learn from a patch-level objective (Section~\ref{sec:analysis}). SPROUT, pretrained by denoising images of crop fields, is competitive on detection and counting, but not on segmentation.

\begin{figure}[t]
    \centering
    \includegraphics[width=0.9\linewidth]{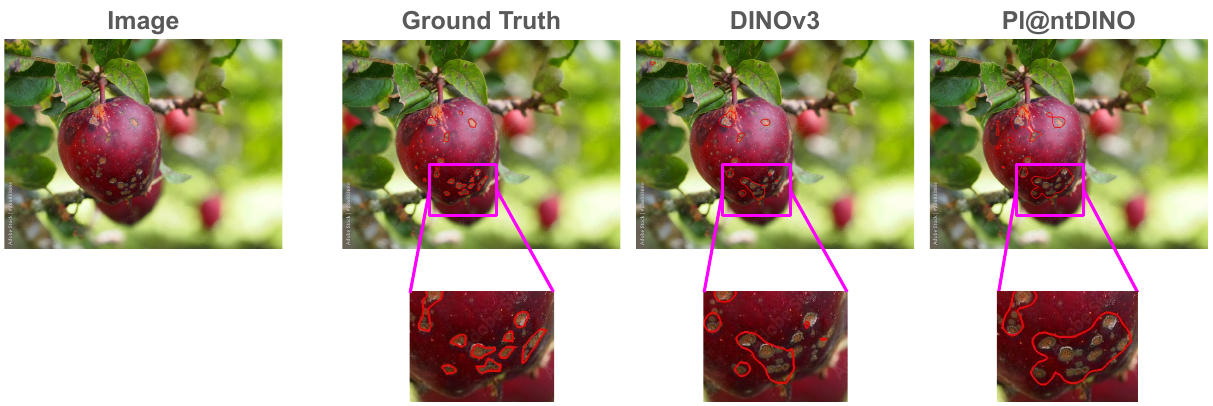}
    \caption{\textbf{Disease segmentation on a PlantSeg image} (apple leaf). Lesions are outlined in red, and the magenta region is enlarged below. Both models predict one label per 16-pixel patch, hence masks coarser than the annotation, but DINOv3 misses several lesions that Pl@ntDINO covers.}
    \label{fig:plantseg-qual}
\end{figure}

\paragraph{Segmentation.}
Pl@ntDINO obtains the best IoU of all models on Oxford Flowers 102 (83.72\%) and PhenoBench (81.13\%), whereas DINOv3 remains the best on the two disease datasets, by 0.8 points on Oilseed rape and 1.5 points on PlantSeg. Both models are far ahead of the supervised ones: on PlantSeg, Pl@ntDINO exceeds the best supervised model by 2.4 points and BioCLIP-2 by 12.6 points. SPROUT is the weakest self-supervised model on segmentation, and nearly fails on the 116 classes of PlantSeg (8.51\% mIoU), which requires recognizing the type of disease.
Pixel-level precision and recall (Table~\ref{tab:seg-pr}) clarify the remaining gap. Pl@ntDINO obtains the highest precision of all compared models on PlantSeg, Flowers 102, and PhenoBench, and the highest recall on Flowers 102 and PhenoBench; on PlantSeg, the gap with DINOv3 comes from recall. On Oilseed rape, Pl@ntDINO has a slightly higher recall than DINOv3 (68.09\% vs.\ 67.61\%) but a lower precision, a tendency that becomes a clear over-segmentation without Gram anchoring (Section~\ref{sec:scale-queries}); before high-resolution adaptation, Pl@ntNet-289M (I+II) matches DINOv3 on this dataset (Table~\ref{tab:large-scale}). Figure~\ref{fig:plantseg-qual} shows a PlantSeg example in which Pl@ntDINO covers more lesions than DINOv3: since the linear head predicts one label per 16-pixel patch, small lesions yield coarse masks that IoU penalizes even when the lesions are correctly detected. The remaining gap on disease segmentation may come from the fact that DINOv3 inherits its dense features from a 7B teacher, whereas our Gram teacher is a ViT-L.

\begin{figure}[t]
    \centering
    \includegraphics[width=0.9\linewidth]{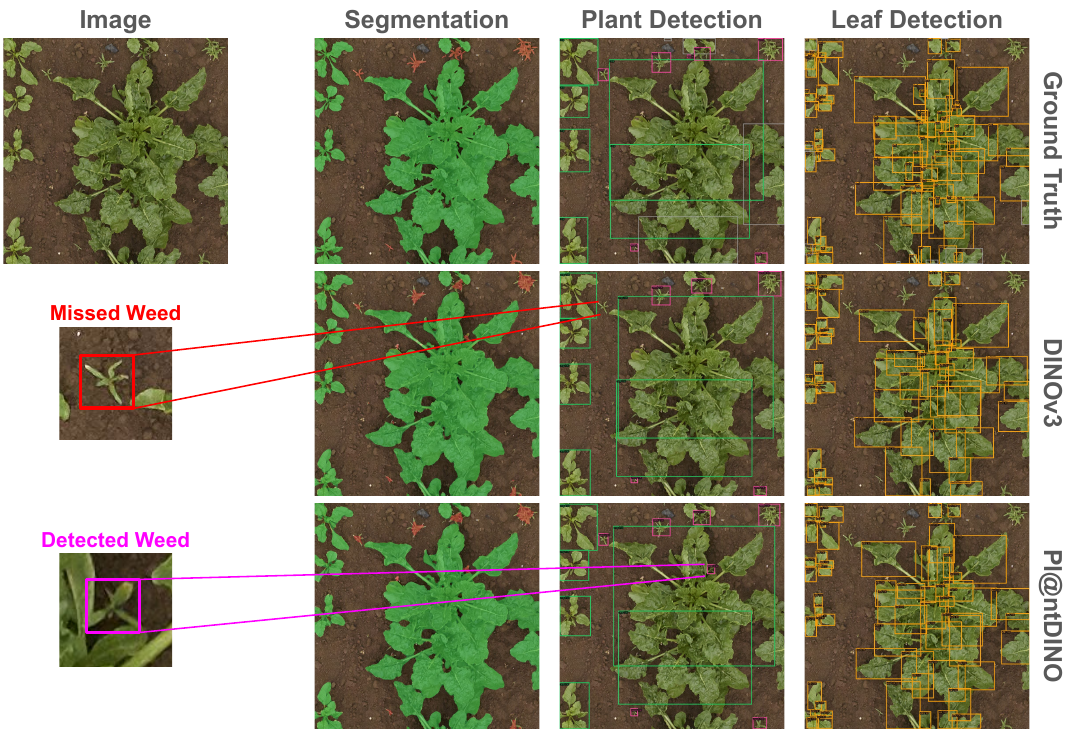}
    \caption{\textbf{Segmentation and detection on a PhenoBench image.} Columns: input image, semantic segmentation (crops in green, weeds in red), plant detection, and leaf detection; rows: ground truth, DINOv3, and Pl@ntDINO. Red inset: a small weed missed by DINOv3. Magenta inset: an unannotated weed detected by Pl@ntDINO, counted as a false positive.}
    \label{fig:phenobench-qual}
\end{figure}

\paragraph{Detection.}
Pl@ntDINO obtains the best results on all detection metrics, with 48.25\% mAP for plants and 42.48\% for leaves, against 46.95\% and 40.80\% for DINOv3. The gains are largest at the strict AP75 threshold (+2.7 points for plants and +3.4 points for leaves, against +1.2 and +0.1 points at AP50; Table~\ref{tab:det-count-full}), which indicates more precise localization rather than only more detections. Both high-resolution adaptation and Gram anchoring contribute to these results (Section~\ref{sec:scale-gram}): PhenoBench images are $1024\times1024$ UAV images containing many small, touching leaves, whose separation benefits from features that are adapted to large inputs and locally consistent.
Figure~\ref{fig:phenobench-qual} illustrates these results. DINOv3 and Pl@ntDINO produce similar semantic segmentations but differ on small plants, the hardest instances to detect. DINOv3 misses a small weed on bare soil, which Pl@ntDINO detects. Pl@ntDINO also detects a small weed within the crop canopy that is missing from the annotations; such detections count as false positives, so the reported mAP may slightly underestimate its detection quality. Detecting small weeds early, including those hidden among crops, is precisely what precision weeding requires.
SPROUT, whose pretraining images of crop fields resemble those of PhenoBench, reaches 41.04\% and 35.15\% mAP, ahead of SimDINOv2 and of all supervised models, but behind DINOv3 and Pl@ntDINO. Supervised models are at least 12 points of mAP behind all self-supervised models, and more than 21 points behind Pl@ntDINO. The plant-specific supervised models, Pl@ntNet-Sup and BioCLIP-2, are even below IN21K-Sup, consistent with the noisy patch features they produce (Figure~\ref{fig:pca}).

\paragraph{Counting.}
Since the LOCA head matches the exemplars against the feature map of the image, counting also depends on patch features. Pl@ntDINO obtains the best results on all metrics, with an MAE of 17.05 and an $R^2$ of 0.79, against 19.32 and 0.71 for SPROUT, the second-best model, 20.62 and 0.67 for DINOv3, and 22.38 and 0.67 for the best supervised model, BioCLIP-2; this is also the lowest MAE of all models in our study (Tables~\ref{tab:study-domain} and~\ref{tab:gram}). Plant pretraining matters strongly for this task: our models trained from scratch on one million plant images reach an MAE of 17.39 to 19.17, against 26.72 on ImageNet-1K.

\section{Analysis of Patch Features}
\label{sec:analysis}

\begin{figure}[t]
    \centering
    \includegraphics[width=\linewidth]{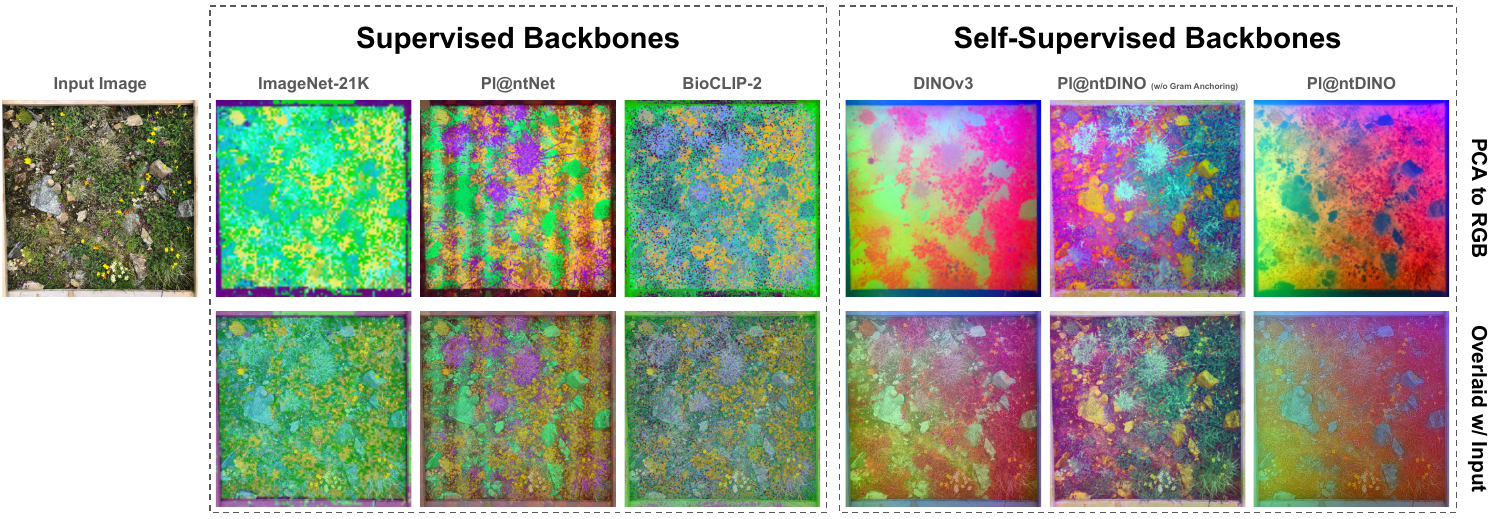}
    \caption{\textbf{First three principal components of patch features} on a $3024\times3024$ vegetation plot, mapped to RGB (top) and overlaid on the image (bottom), for supervised (IN21K-Sup, Pl@ntNet-Sup, BioCLIP-2) and self-supervised backbones (DINOv3, Pl@ntDINO w/o Gram, Pl@ntDINO).}
    \label{fig:pca}
\end{figure}

The dense results above depend on the structure of patch features. Following common practice \citep{dinov2,dinov3}, we visualize it on a high-resolution vegetation plot, the type of image used in multi-species recognition.

\paragraph{Supervised models produce noisy patch features.}
Figure~\ref{fig:pca} projects the patch features of each model onto their first three principal components. The three supervised models produce noisy maps with little correspondence to the structure of the scene. IN21K-Sup mostly shows high-frequency speckle, in which neither plants nor rocks are delineated. Pl@ntNet-Sup exhibits periodic stripe artifacts that arise from the interpolation of positional embeddings; some variation associated with vegetation and rocky ground remains visible, but the scene structure is obscured. BioCLIP-2 shows a similar high-frequency pattern, in which rocks are partly visible but individual plants are not delineated. These models supervise only a global image representation and place no constraint on individual patch tokens. A model can therefore produce a strong image-level representation, as BioCLIP-2 does for species classification and full-image multi-species recognition, while its patch features carry little spatially coherent information, which explains its weak results on segmentation, detection, and tiled multi-species recognition.

\paragraph{Self-supervised models encode the scene differently.}
All self-supervised models produce spatially coherent maps, thanks to their patch-level objective. DINOv3 separates rocks from vegetation, but its main components are dominated by smooth, large-scale variations across the image, and the vegetation appears largely as a single region. Pl@ntDINO w/o Gram produces the most detailed map: plant rosettes and tufts appear as compact regions with distinct colors that follow the plant outlines. Pl@ntDINO produces a smoother map, closer to that of DINOv3, in which rocks and bare ground are clearly separated from vegetation, while differences between individual plants are less prominent in the first components.

\begin{figure}[t]
    \centering
    \includegraphics[width=\linewidth]{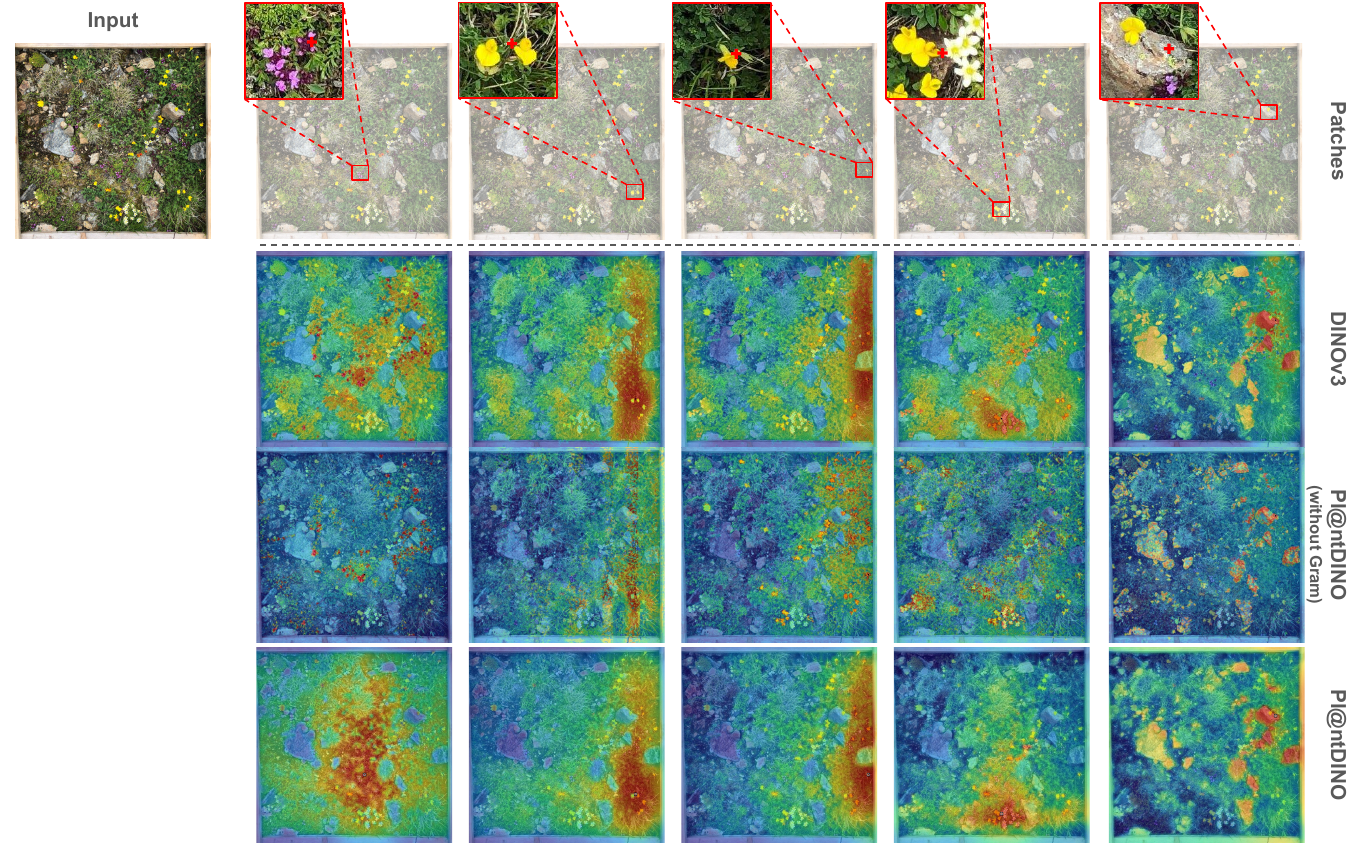}
    \caption{\textbf{Patch similarity maps} on the vegetation plot of Figure~\ref{fig:pca}. Top: five query patches (red cross, enlarged in the insets). Below: cosine similarity between each query and all patches (blue: low, red: high), for DINOv3, Pl@ntDINO w/o Gram, and Pl@ntDINO.}
    \label{fig:patch-sim}
\end{figure}

\paragraph{Gram anchoring makes patch features locally consistent.}
The apparent detail of Pl@ntDINO w/o Gram is misleading. The first principal components show the dominant directions of variation of the features, not whether the features are consistent within an object or a region. Figure~\ref{fig:patch-sim} therefore shows, for five query patches, the cosine similarity between the query and all other patches of the image. With DINOv3 and Pl@ntDINO, the similarity maps are spatially coherent: the response is highest around the query and decreases smoothly with distance, and the rock query highlights the other rocks of the plot as complete regions. Without Gram anchoring, the maps are fragmented: the similarity is spread over isolated patches across the image, vertical stripe artifacts appear for some queries, and the rock query highlights the other rocks only partially, with a speckled response concentrated on their edges. Neighboring patches of the same plant or material are therefore not consistently similar, which is precisely what segmentation requires. This is consistent with the quantitative results: although its principal components look less detailed, Pl@ntDINO obtains better segmentation (64.9 vs.\ 62.9 IoU on average), better calibrated disease masks, and better tiled multi-species recognition than its variant without Gram anchoring (Section~\ref{sec:scale-gram}). Gram anchoring thus trades the most salient differences between individual plants for patch features that are consistent within regions and sharply separated between them, while plant pretraining keeps Pl@ntDINO well ahead of DINOv3 on multi-species recognition and on plant and leaf detection.

\section{Conclusion}
\label{sec:conclusion}

We introduced Pl@ntDINO, a self-supervised foundation model for plant images, obtained by continuing the training of DINOv3 on 289 million images from the Pl@ntNet platform with the complete DINOv3 recipe adapted to plants. Evaluated with frozen features on 17 datasets, Pl@ntDINO obtains the best average performance across species, disease, and variety identification, segmentation, and detection, and the lowest counting error, without using any labels. On species identification, it outperforms on average the label-supervised BioCLIP-2 and the supervised model of the Pl@ntNet application, with the largest gains when few or no labels are available (few-shot recognition and retrieval) and when all the species of a vegetation plot must be recognized from a classifier trained on single plants.

Our study also yields lessons for building domain-specific foundation models. The domain of the pretraining data is decisive for fine-grained recognition, detection, and counting, whereas segmentation depends much less on it. Strict curation is not required: unvalidated identification queries, collected at a far larger scale than validated observations, can be used without any expert filtering, with the clearest benefits on herbarium specimens and scene-level recognition. Starting from a strong general-purpose model brings only small gains on one million plant images, where continued pretraining ends close to a model trained from scratch, whereas continued pretraining on hundreds of millions of plant images improves over DINOv3 on plant recognition. Finally, long continued pretraining degrades dense features, as reported for DINOv3 at web scale, and Gram anchoring with a teacher taken from a shorter run of the same recipe restores them, as shown both by dense benchmarks and by patch similarity maps.

\paragraph{Future work.}
First, identification queries are used here without any selection. Automatic data rebalancing, which balances visual concepts and benefits web-scale pretraining \citep{dinov2,curation}, did not help in our preliminary experiments on one million plant images, but it was designed for much larger uncurated pools. Applying it, or curation methods adapted to fine-grained domains such as filtering non-plant content, to hundreds of millions of identification queries could extract more value from them while reducing redundancy and noise. At the same time, the inclusion of unfiltered identification queries exposes Pl@ntDINO during pretraining to the image distribution encountered by Pl@ntNet in production, including blurred images, cluttered scenes, and poorly framed photographs. This may improve robustness to real-world imaging conditions, a hypothesis that we plan to evaluate on held-out identification queries in future work. Second, the pretraining data could cover more imaging domains, such as drone and robot imagery of fields and forests, digitized herbarium collections, camera traps, and microscopy, to learn representations that generalize across domains, as required by herbarium-to-field transfer or vegetation monitoring. Third, the taxonomic and structural scope could be extended beyond the mostly herbaceous plants that dominate citizen-science photographs, for instance to trees, through images of bark, canopies, and whole trees, which matter for forest inventories. Finally, scaling the model and distilling it into smaller architectures that run on mobile devices for field use are natural extensions.
By releasing Pl@ntDINO, we hope to provide the plant science community with a strong and reusable backbone that reduces the labeled data and computation needed to develop new applications.



\subsubsection*{Acknowledgments}
We warmly thank Oriane Siméoni (Meta) for her careful review of this paper, her advice on improving its readability, and insightful discussions on Gram anchoring, which led us to include it in our training recipe. Our work also builds on DINOv3, and we thank its authors for releasing their paper, model weights, and code.
This work was funded by the French National Research Agency (ANR) through the grant Pl@ntAgroEco 22-PEAE-0009. The research described in this paper was also funded by the European Commission through the BEAGLE project (Biodiversity methods for advanced monitoring at large scales), which received funding from the European Union's Horizon Europe research and innovation programme under grant agreement 101288886. The content of this paper reflects only the views of the authors, and the European Commission cannot be held responsible for any use which may be made of the information contained therein. This work was granted access to the HPC resources of IDRIS (Jean Zay supercomputer) under the allocation 2025-A0191011389 made by GENCI.

\bibliography{tmlr}
\bibliographystyle{tmlr}

\appendix

\section{Implementation details}
\label{app:implementation}

We build on the official DINOv3 code base \citep{dinov3}. Table~\ref{tab:hparams-arch} gives the architecture and loss settings, Table~\ref{tab:hparams-opt} the optimization settings of each training stage, and Table~\ref{tab:hparams-aug} the augmentation parameters. Medium-scale models trained from scratch follow the ImageNet-scale configuration of the official DINOv3 repository and are trained for 125k iterations. The medium-scale model continued from DINOv3 on iNat21-Plantae uses the same configuration and schedule.

\begin{table}[h]
\centering
\small
\caption{\textbf{Architecture and loss hyperparameters}, shared by all training stages unless stated otherwise.}
\label{tab:hparams-arch}
\begin{tabular}{@{}ll@{}}
\toprule
\multicolumn{2}{@{}l}{\textbf{Backbone}} \\
\midrule
Architecture & ViT-L/16 (patch size 16) \\
Position embeddings & Axial RoPE (base $100$), coordinate rescaling factor $2$ \\
Register tokens & 4 \\
FFN & MLP, expansion ratio $4$ \\
LayerScale init.\ & $10^{-5}$ \\
Stochastic depth rate & $0.3$ \\
Biases (QKV / projection / FFN) & yes / yes / yes \\
Normalization & LayerNorm \\
\midrule
\multicolumn{2}{@{}l}{\textbf{Projection heads} (separate DINO and iBOT heads)} \\
\midrule
Layers / hidden dim.\ / bottleneck dim.\ & 3 / 2048 / 256 \\
Number of prototypes $K$ & 65{,}536 \\
\midrule
\multicolumn{2}{@{}l}{\textbf{Losses}} \\
\midrule
Weights of $\Ldino$ / $\Libot$ / $\Lkoleo$ & $1.0$ / $1.0$ / $0.1$ \\
Weight of local crops in $\Ldino$ & $1.0$ (Stages I and III); $0.5$ (Stage II) \\
Gram loss weight $\wgram$ (Stage II) & $0\rightarrow2$ over the first 1k iterations, then $2$ \\
Gram tokens & all patch tokens, $\ell_2$-normalized, per image \\
Gram teacher (Stage II) & initialized from Pl@ntNet-19M (I) (200k iterations); \\
 & replaced by the EMA teacher every 10k iterations (3 updates) \\
Gram teacher input & global crops at $512\times512$, without color distortions; \\
 & patch features resized to the student grid (bicubic) \\
Teacher centering & Sinkhorn--Knopp \\
iBOT masking & $50\%$ of images masked; mask ratio sampled in $[0.1,0.5]$ \\
Student temperature $\tau_s$ & 0.1 \\
\bottomrule
\end{tabular}
\end{table}

\begin{table}[h]
\centering
\small
\caption{\textbf{Optimization hyperparameters} of the three training stages. One epoch is 1{,}000 iterations.}
\label{tab:hparams-opt}
\begin{adjustbox}{max width=\textwidth}
\begin{tabular}{@{}llll@{}}
\toprule
& \textbf{Stage I: pretraining} & \textbf{Stage II: Gram anchoring} & \textbf{Stage III: high-res.\ adaptation} \\
\midrule
Iterations & 200k / 1M & 200k & 30k \\
Global batch size & 2048 & 2048 & 2048 \\
Optimizer & AdamW ($\beta_1{=}0.9$, $\beta_2{=}0.999$) & AdamW ($\beta_1{=}0.9$, $\beta_2{=}0.999$) & AdamW ($\beta_1{=}0.9$, $\beta_2{=}0.999$) \\
Base learning rate & $10^{-4}$ & $3\times10^{-5}$ (constant) & $2.5\times10^{-5}$ \\
LR scaling rule & $\sqrt{B/1024}$ & $\sqrt{B/1024}$ & $\sqrt{B/1024}$ \\
LR warmup (epochs) & 10 & 0 & 0 \\
Minimum LR & $10^{-6}$ & -- & $10^{-6}$ \\
Weight decay & $0.04\rightarrow0.4$ & $0.04$ (constant) & $0.04$ (constant) \\
Layer-wise LR decay & $0.9$ & $0.9$ & $0.9$ \\
Patch-embedding LR multiplier & $0.2$ & $0.2$ & $0.2$ \\
Gradient clipping & $3.0$ & $3.0$ & $3.0$ \\
Last head layer frozen (epochs) & 1 & 0 & 0 \\
Teacher EMA momentum $m$ & $0.992\rightarrow1$ & $0.999$ (constant) & $0.999$ (constant) \\
Teacher temperature $\tau_t$ & $0.04\rightarrow0.07$ (30 warmup epochs) & $0.07$ (constant) & $0.07$ (constant) \\
Global crops (size) & $2\times256$ & $2\times256$ (Gram teacher: $2\times512$) & $2\times\{512,768\}$ \\
Local crops (size) & $8\times112$ & $8\times112$ & $8\times\{112,168,224,336\}$ \\
Horizontal flips & yes & no & yes \\
Gram loss & no & yes & no \\
\midrule
\multicolumn{4}{@{}l}{\textbf{Precision and system}} \\
\midrule
Parameter / reduction dtype & \multicolumn{3}{l}{bf16 / fp32} \\
Distributed training & \multicolumn{3}{l}{FSDP (sharded gradients and optimizer states), \texttt{torch.compile}} \\
Hardware & \multicolumn{3}{l}{32 GPUs} \\
\bottomrule
\end{tabular}
\end{adjustbox}
\end{table}

\begin{table}[h]
\centering
\small
\caption{\textbf{Augmentation hyperparameters.} Gaussian blur, grayscale conversion, and solarization are not used, and horizontal flips are disabled during Gram anchoring.}
\label{tab:hparams-aug}
\begin{tabular}{@{}lll@{}}
\toprule
\textbf{Transformation} & \textbf{Parameters} & \textbf{Probability} \\
\midrule
Random resized crop (bicubic) & global scale $[0.32,1]$; local scale $[0.05,0.32]$ & 1 \\
Horizontal flip & -- & 0.5 \\
Color jitter & brightness $0.4$, contrast $0.4$, saturation $0.2$, hue $0.1$ & 0.8 \\
Posterize & $\{3,4,5\}$ bits & 0.5 \\
Random affine & rotation $\pm10^\circ$, translation $\leq10\%$ & 0.3 \\
Normalization & mean $(0.442,0.469,0.326)$, std $(0.235,0.221,0.232)$ & 1 \\
\bottomrule
\end{tabular}
\end{table}

\section{Evaluation details}
\label{app:eval}

\paragraph{Few-shot classification.} SimpleShot \citep{simpleshot} classifies each query image by its nearest class centroid in the feature space. Results are averaged over five samplings of the support set; standard deviations are between 0.1 and 3.3 points for species and between 0.6 and 3.4 points for diseases.

\paragraph{Multi-species recognition.} For tiled inference, we follow the official PlantCLEF2026 baseline \citep{plantclef2026}: each plot image is cut into overlapping tiles of $518\times518$ pixels with a stride of 259 pixels, the linear classifier is applied to each tile, and the top-2 species of each tile with a confidence above 0.1 are added to the predicted set. For full-image inference, the complete plot image is resized once and the same rule is applied to the single prediction. Plot images are grouped into transects, and we report the transect-averaged sample F1 score.

\paragraph{Variety identification.} For Grapevine, we build an observation-disjoint validation split from the training set. For all crops, the class probabilities of the images of an observation are averaged before taking the argmax.

\paragraph{Detection and counting.} Detection follows the PhenoBench protocol \citep{phenobench}: partially visible instances are ignored, and we report COCO-style metrics on the official validation split, as test labels are hidden. Counting follows the 3-shot protocol of TPC-268 \citep{tpc268}.

\section{Additional results}
\label{app:additional}

This appendix reports the per-dataset results of our medium-scale models (Table~\ref{tab:medium-scale}) and of all our large-scale models (Table~\ref{tab:large-scale}), the complete detection and counting metrics (Table~\ref{tab:det-count-full}), the pixel-level precision and recall of segmentation (Table~\ref{tab:seg-pr}), and ImageNet-1K and PlantVillage results (Table~\ref{tab:imagenet-plantvillage}).

\begin{table}[h]
\centering
\caption{\textbf{Per-dataset results of the medium-scale models} (Section~\ref{sec:study}), with DINOv3 as reference. Bold: best of each row. --: not evaluated, as the pretraining images include the retrieval database.}
\label{tab:medium-scale}
\scriptsize
\setlength{\tabcolsep}{4pt}
\begin{adjustbox}{max width=\textwidth}
\begin{tabular}{@{}lccccc@{}}
\toprule
& \multicolumn{3}{c}{From scratch} & From DINOv3 & Reference \\
\cmidrule(lr){2-4} \cmidrule(lr){5-5} \cmidrule(l){6-6}
Benchmark & ImageNet-1K & iNat21-Plantae & PlantCLEF2024 & iNat21-Plantae & DINOv3 \\
\midrule
\multicolumn{6}{@{}l}{\textit{Species identification}} \\
iNat18 linear & 57.06 & 89.00 & 84.66 & \textbf{89.76} & 85.99 \\
iNat21 linear & 67.30 & 90.05 & 89.14 & \textbf{90.48} & 88.26 \\
iNat18 20-NN & 36.76 & 82.90 & 76.81 & \textbf{83.94} & 74.89 \\
iNat21 20-NN & 45.12 & 86.59 & 82.51 & \textbf{87.48} & 83.46 \\
PlantNet 1-shot & 36.84 & 80.41 & \textbf{84.35} & 79.63 & 73.19 \\
PlantNet 5-shot & 57.10 & 89.55 & \textbf{92.82} & 89.26 & 87.66 \\
Medicinal Leaf 1-shot & 82.19 & 91.79 & 88.59 & 92.64 & \textbf{95.75} \\
Medicinal Leaf 5-shot & 95.02 & 98.72 & 98.01 & 99.02 & \textbf{99.82} \\
PlantCLEF2025 tiled F1 & 5.23 & 15.87 & 19.07 & 14.15 & \textbf{24.38} \\
PlantCLEF2025 full-image F1 & 1.83 & 14.67 & 9.08 & \textbf{17.91} & 17.20 \\
Herbarium 2019 Top-1 & 67.94 & 78.95 & \textbf{79.43} & 79.10 & 79.25 \\
PlantCLEF2020 MRR & 1.72 & 16.03 & 12.04 & 14.86 & \textbf{27.18} \\
Retrieval iNat18 mAP@all & 8.66 & -- & \textbf{43.97} & -- & 42.70 \\
Retrieval iNat21 mAP@all & 4.15 & -- & \textbf{38.84} & -- & 35.75 \\
\midrule
\multicolumn{6}{@{}l}{\textit{Disease identification}} \\
Deep-Plant-Disease linear & 77.67 & 78.97 & 78.92 & 78.63 & \textbf{79.76} \\
Deep-Plant-Disease 20-NN & 76.15 & \textbf{77.20} & 76.89 & 76.87 & 77.14 \\
PlantDoc 1-shot & 26.53 & 34.76 & 34.30 & 33.92 & \textbf{42.43} \\
PlantDoc 5-shot & 41.21 & 52.87 & 53.14 & 51.89 & \textbf{58.29} \\
\midrule
\multicolumn{6}{@{}l}{\textit{Variety identification}} \\
Banana linear & 67.72 & 72.45 & 72.17 & 71.59 & \textbf{76.18} \\
Grapevine linear & 38.24 & 44.12 & 44.12 & 44.12 & \textbf{73.53} \\
Market Garden linear & 66.67 & 71.93 & 70.18 & \textbf{73.68} & 71.93 \\
Banana 20-NN & 46.48 & 51.94 & 52.08 & 49.64 & \textbf{54.52} \\
Grapevine 20-NN & 20.59 & 14.71 & \textbf{23.53} & 20.59 & \textbf{23.53} \\
Market Garden 20-NN & 59.65 & 66.67 & 64.91 & 66.67 & \textbf{68.42} \\
\midrule
\multicolumn{6}{@{}l}{\textit{Dense prediction}} \\
Oilseed rape IoU & 49.87 & 50.68 & 50.49 & 49.54 & \textbf{51.76} \\
Oilseed rape precision & 65.77 & 66.54 & 65.44 & 65.49 & \textbf{68.83} \\
Oilseed rape recall & 67.36 & 68.01 & \textbf{68.85} & 67.04 & 67.61 \\
Oilseed rape area ratio & 1.02 & 1.02 & 1.05 & 1.02 & 0.98 \\
PlantSeg mIoU & 38.40 & 37.51 & 39.18 & 37.08 & \textbf{45.25} \\
Oxford Flowers 102 IoU & 82.31 & 82.77 & 82.64 & 82.19 & \textbf{82.96} \\
PhenoBench mIoU & 77.40 & 78.55 & 80.19 & 78.66 & \textbf{80.45} \\
PhenoBench plant mAP & 35.86 & 40.84 & 42.06 & 42.31 & \textbf{46.95} \\
PhenoBench plant AP75 & 37.89 & 42.83 & 43.42 & 43.71 & \textbf{49.05} \\
PhenoBench leaf mAP & 30.39 & 33.42 & 34.07 & 34.82 & \textbf{40.80} \\
PhenoBench leaf AP75 & 27.92 & 32.61 & 32.79 & 34.02 & \textbf{43.42} \\
TPC-268 MAE $\downarrow$ & 26.72 & \textbf{17.39} & 19.17 & 18.06 & 20.62 \\
TPC-268 $R^2$ & 0.46 & 0.76 & 0.73 & \textbf{0.77} & 0.67 \\
\midrule
\multicolumn{6}{@{}l}{\textit{Generic and biased benchmarks}} \\
ImageNet-1K linear & 83.35 & 54.92 & 56.41 & 55.51 & \textbf{87.07} \\
ImageNet-1K 20-NN & 82.05 & 38.81 & 39.57 & 38.23 & \textbf{85.24} \\
PlantVillage 1-shot & 58.79 & \textbf{71.36} & 65.65 & 70.04 & 67.85 \\
PlantVillage 5-shot & 82.78 & \textbf{88.33} & 86.15 & 86.98 & 83.35 \\
\bottomrule
\end{tabular}
\end{adjustbox}
\end{table}

\begin{table}[h]
\centering
\caption{\textbf{Per-dataset results of the large-scale models} (Section~\ref{sec:scaling}), with DINOv3 as reference. Bold: best of each row. $^\circ$\,Pl@ntDINO w/o Gram. $^\star$\,Pl@ntDINO.}
\label{tab:large-scale}
\scriptsize
\setlength{\tabcolsep}{3pt}
\begin{adjustbox}{max width=\textwidth}
\begin{tabular}{@{}lccccccc@{}}
\toprule
& \multicolumn{2}{c}{Pl@ntNet-19M (200k)} & \multicolumn{4}{c}{Pl@ntNet-289M (1M)} & Reference \\
\cmidrule(lr){2-3} \cmidrule(lr){4-7} \cmidrule(lr){8-8}
Benchmark & I & I+III & I & I+III$^\circ$ & I+II & I+II+III$^\star$ & DINOv3 \\
\midrule
\multicolumn{8}{@{}l}{\textit{Species identification}} \\
iNat18 linear & 90.33 & 90.78 & 91.26 & 91.18 & 91.00 & \textbf{91.35} & 85.99 \\
iNat21 linear & 92.11 & 92.01 & 92.22 & 92.45 & 92.37 & \textbf{92.68} & 88.26 \\
iNat18 20-NN & 84.71 & 83.77 & 85.18 & 83.85 & 84.96 & \textbf{85.20} & 74.89 \\
iNat21 20-NN & 88.21 & 88.71 & 88.85 & 88.70 & 88.97 & \textbf{89.50} & 83.46 \\
PlantNet 1-shot & 89.66 & \textbf{90.54} & 88.12 & 89.91 & 90.38 & 89.85 & 73.19 \\
PlantNet 5-shot & 94.19 & \textbf{95.04} & 93.55 & 94.51 & 93.69 & 93.51 & 87.66 \\
Medicinal Leaf 1-shot & 98.17 & 98.05 & \textbf{99.45} & 99.26 & 98.19 & 98.30 & 95.75 \\
Medicinal Leaf 5-shot & 99.75 & 99.77 & \textbf{99.98} & \textbf{99.98} & 99.79 & 99.93 & 99.82 \\
PlantCLEF2025 tiled F1 & 25.63 & 32.95 & 20.66 & 31.82 & \textbf{35.58} & 32.16 & 24.38 \\
PlantCLEF2025 full-image F1 & 24.08 & 23.00 & \textbf{27.56} & 25.83 & 21.02 & 22.27 & 17.20 \\
Herbarium 2019 Top-1 & 82.42 & 81.67 & 83.99 & \textbf{84.70} & 83.69 & 83.91 & 79.25 \\
PlantCLEF2020 MRR & 28.50 & 28.01 & 30.80 & \textbf{34.53} & 28.05 & 30.54 & 27.18 \\
Retrieval iNat18 mAP@all & 63.18 & 63.29 & 65.49 & 65.34 & 66.79 & \textbf{68.22} & 42.70 \\
Retrieval iNat21 mAP@all & 55.82 & 55.82 & 58.69 & 58.22 & 59.94 & \textbf{61.36} & 35.75 \\
\midrule
\multicolumn{8}{@{}l}{\textit{Disease identification}} \\
Deep-Plant-Disease linear & \textbf{80.50} & 80.31 & 80.47 & 80.24 & 80.21 & 80.04 & 79.76 \\
Deep-Plant-Disease 20-NN & 76.95 & 76.29 & 76.91 & 75.90 & 76.30 & 75.82 & \textbf{77.14} \\
PlantDoc 1-shot & 45.58 & 44.46 & 45.51 & \textbf{46.48} & 45.77 & 45.70 & 42.43 \\
PlantDoc 5-shot & \textbf{59.75} & 56.21 & 58.58 & 56.13 & 58.94 & 57.16 & 58.29 \\
\midrule
\multicolumn{8}{@{}l}{\textit{Variety identification}} \\
Banana linear & 78.19 & 78.62 & 77.47 & 76.76 & \textbf{79.63} & 79.34 & 76.18 \\
Grapevine linear & 67.65 & 76.47 & 70.59 & 76.47 & 64.71 & \textbf{79.41} & 73.53 \\
Market Garden linear & 70.18 & 68.42 & \textbf{75.44} & 68.42 & 68.42 & 68.42 & 71.93 \\
Banana 20-NN & 51.65 & \textbf{58.54} & 51.51 & 53.08 & 57.82 & 58.39 & 54.52 \\
Grapevine 20-NN & 14.71 & 35.29 & 14.71 & 20.59 & 35.29 & \textbf{44.12} & 23.53 \\
Market Garden 20-NN & 57.89 & 64.91 & 64.91 & 63.16 & 63.16 & 63.16 & \textbf{68.42} \\
\midrule
\multicolumn{8}{@{}l}{\textit{Dense prediction}} \\
Oilseed rape IoU & 50.56 & 49.30 & 50.96 & 49.31 & \textbf{51.76} & 50.97 & \textbf{51.76} \\
Oilseed rape precision & 65.31 & 64.38 & 65.18 & 61.91 & 67.82 & 66.97 & \textbf{68.83} \\
Oilseed rape recall & 69.13 & 67.79 & 70.02 & \textbf{70.78} & 68.62 & 68.09 & 67.61 \\
Oilseed rape area ratio & 1.06 & 1.05 & 1.07 & 1.14 & 1.01 & 1.02 & 0.98 \\
PlantSeg mIoU & 43.36 & 42.64 & 43.86 & 43.13 & 44.77 & 43.73 & \textbf{45.25} \\
Oxford Flowers 102 IoU & 81.99 & 81.78 & 81.75 & 81.38 & 83.62 & \textbf{83.72} & 82.96 \\
PhenoBench mIoU & 80.28 & 79.44 & 79.27 & 77.63 & 80.50 & \textbf{81.13} & 80.45 \\
PhenoBench plant mAP & 45.56 & 47.04 & 45.70 & 47.40 & 44.73 & \textbf{48.25} & 46.95 \\
PhenoBench plant AP75 & 47.65 & 49.81 & 48.13 & 50.65 & 46.70 & \textbf{51.70} & 49.05 \\
PhenoBench leaf mAP & 38.20 & 41.37 & 38.63 & 41.96 & 38.70 & \textbf{42.48} & 40.80 \\
PhenoBench leaf AP75 & 40.01 & 45.15 & 40.62 & 45.57 & 40.47 & \textbf{46.86} & 43.42 \\
TPC-268 MAE $\downarrow$ & 20.33 & 21.60 & 21.61 & 18.32 & 17.54 & \textbf{17.05} & 20.62 \\
TPC-268 $R^2$ & 0.69 & 0.66 & 0.67 & 0.74 & 0.77 & \textbf{0.79} & 0.67 \\
\midrule
\multicolumn{8}{@{}l}{\textit{Generic and biased benchmarks}} \\
ImageNet-1K linear & 79.80 & 78.74 & 81.22 & 81.42 & 79.86 & 80.64 & \textbf{87.07} \\
ImageNet-1K 20-NN & 74.02 & 74.27 & 77.46 & 77.97 & 76.82 & 77.47 & \textbf{85.24} \\
PlantVillage 1-shot & 67.54 & 66.75 & 69.30 & 66.84 & \textbf{71.67} & 69.45 & 67.85 \\
PlantVillage 5-shot & 86.75 & 83.67 & 85.43 & 82.03 & \textbf{86.77} & 83.77 & 83.35 \\
\bottomrule
\end{tabular}
\end{adjustbox}
\end{table}

\begin{table}[h]
\centering
\caption{\textbf{Complete detection and counting metrics}: COCO-style mAP, AP50, and AP75 (\%) on PhenoBench, and MAE, RMSE, and $R^2$ on TPC-268 (3-shot).}
\label{tab:det-count-full}
\footnotesize
\setlength{\tabcolsep}{4pt}
\begin{tabular}{@{}lccc@{\hspace{8pt}}ccc@{\hspace{8pt}}ccc@{}}
\toprule
& \multicolumn{3}{c}{Plant detection} & \multicolumn{3}{c}{Leaf detection} & \multicolumn{3}{c}{Counting} \\
\cmidrule(lr){2-4} \cmidrule(lr){5-7} \cmidrule(l){8-10}
Model & mAP & AP50 & AP75 & mAP & AP50 & AP75 & MAE\,$\downarrow$ & RMSE\,$\downarrow$ & $R^2$\,$\uparrow$ \\
\midrule
\multicolumn{10}{@{}l}{\sv{\textit{Supervised (reference)}}} \\
\sv{Pl@ntNet-Sup} & \sv{19.14} & \sv{33.15} & \sv{20.54} & \sv{6.56} & \sv{17.59} & \sv{3.23} & \sv{22.97} & \sv{52.68} & \sv{0.58} \\
\sv{IN21K-Sup} & \sv{26.74} & \sv{48.52} & \sv{26.69} & \sv{19.59} & \sv{45.78} & \sv{12.76} & \sv{28.30} & \sv{56.84} & \sv{0.51} \\
\sv{BioCLIP-2} & \sv{16.09} & \sv{28.30} & \sv{17.16} & \sv{3.61} & \sv{11.64} & \sv{1.02} & \sv{22.38} & \sv{46.11} & \sv{0.67} \\
\midrule
\multicolumn{10}{@{}l}{\textit{Self-supervised}} \\
SPROUT & 41.04 & 68.36 & 43.45 & 35.15 & 64.31 & 35.49 & \underline{19.32} & \underline{43.60} & \underline{0.71} \\
SimDINOv2 & 39.25 & 67.21 & 39.32 & 33.09 & 64.38 & 30.77 & 21.61 & 46.73 & 0.67 \\
DINOv3 & \underline{46.95} & \underline{73.77} & \underline{49.05} & \underline{40.80} & \underline{70.92} & \underline{43.42} & 20.62 & 46.78 & 0.67 \\
\rowcolor{ours}\textbf{Pl@ntDINO} (ours) & \textbf{48.25} & \textbf{74.96} & \textbf{51.70} & \textbf{42.48} & \textbf{71.02} & \textbf{46.86} & \textbf{17.05} & \textbf{37.25} & \textbf{0.79} \\
\bottomrule
\end{tabular}
\end{table}

\begin{table}[h]
\centering
\caption{\textbf{Pixel-level precision and recall of segmentation} (\%), macro-averaged over classes for PlantSeg and PhenoBench.}
\label{tab:seg-pr}
\footnotesize
\setlength{\tabcolsep}{4pt}
\begin{tabular}{@{}lcccccccc@{}}
\toprule
& \multicolumn{2}{c}{Oilseed rape} & \multicolumn{2}{c}{PlantSeg} & \multicolumn{2}{c}{Flowers 102} & \multicolumn{2}{c}{PhenoBench} \\
\cmidrule(lr){2-3} \cmidrule(lr){4-5} \cmidrule(lr){6-7} \cmidrule(l){8-9}
Model & Prec. & Rec. & Prec. & Rec. & Prec. & Rec. & Prec. & Rec. \\
\midrule
\multicolumn{9}{@{}l}{\sv{\textit{Supervised (reference)}}} \\
\sv{Pl@ntNet-Sup} & \sv{59.09} & \sv{65.80} & \sv{60.19} & \sv{54.23} & \sv{88.73} & \sv{90.65} & \sv{89.95} & \sv{82.22} \\
\sv{IN21K-Sup} & \sv{47.73} & \sv{57.96} & \sv{55.40} & \sv{45.05} & \sv{83.11} & \sv{85.53} & \sv{81.94} & \sv{73.14} \\
\sv{BioCLIP-2} & \sv{56.58} & \sv{62.46} & \sv{50.56} & \sv{42.95} & \sv{83.79} & \sv{89.28} & \sv{86.69} & \sv{78.02} \\
\midrule
\multicolumn{9}{@{}l}{\textit{Self-supervised}} \\
SPROUT & 60.33 & 60.31 & 35.13 & 10.41 & 85.71 & 90.72 & 87.34 & 77.39 \\
SimDINOv2 & 66.37 & \textbf{68.32} & \underline{61.44} & 55.06 & 88.05 & \underline{91.92} & 88.26 & 85.45 \\
DINOv3 & \textbf{68.83} & 67.61 & 61.38 & \textbf{58.82} & \underline{89.86} & 91.53 & \underline{89.79} & \underline{86.09} \\
\rowcolor{ours}\textbf{Pl@ntDINO} (ours) & \underline{66.97} & \underline{68.09} & \textbf{61.60} & \underline{56.47} & \textbf{90.33} & \textbf{91.96} & \textbf{90.36} & \textbf{86.66} \\
\bottomrule
\end{tabular}
\end{table}

\begin{table}[h]
\centering
\caption{\textbf{ImageNet-1K and PlantVillage} (Top-1, \%). PlantVillage (SimpleShot, mean of five samplings) is excluded from the main evaluation because of its capture biases \citep{noyan2022}.}
\label{tab:imagenet-plantvillage}
\footnotesize
\setlength{\tabcolsep}{5pt}
\begin{tabular}{@{}lcccc@{}}
\toprule
& \multicolumn{2}{c}{ImageNet-1K} & \multicolumn{2}{c}{PlantVillage} \\
\cmidrule(lr){2-3} \cmidrule(l){4-5}
Model & Linear & 20-NN & 1-shot & 5-shot \\
\midrule
\multicolumn{5}{@{}l}{\sv{\textit{Supervised (reference)}}} \\
\sv{Pl@ntNet-Sup} & \sv{82.36} & \sv{79.32} & \sv{68.79} & \sv{85.76} \\
\sv{IN21K-Sup} & \sv{77.08} & \sv{75.31} & \sv{55.49} & \sv{77.28} \\
\sv{BioCLIP-2} & \sv{80.53} & \sv{75.47} & \sv{66.33} & \sv{83.67} \\
\midrule
\multicolumn{5}{@{}l}{\textit{Self-supervised}} \\
SPROUT & 27.75 & 16.20 & 42.02 & 63.47 \\
SimDINOv2 & 71.52 & 54.62 & \textbf{70.54} & \textbf{87.73} \\
DINOv3 & \textbf{87.07} & \textbf{85.24} & 67.85 & 83.35 \\
\rowcolor{ours}\textbf{Pl@ntDINO} (ours) & \underline{80.64} & \underline{77.47} & \underline{69.45} & \underline{83.77} \\
\bottomrule
\end{tabular}
\end{table}

Continued pretraining on plant images reduces ImageNet-1K accuracy compared with the general-purpose initialization, from 87.07\% to 80.64\% with linear probing. The resulting accuracy remains on par with BioCLIP-2 (80.53\%), close to Pl@ntNet-Sup (82.36\%), and far above SimDINOv2 (71.52\%) and our medium-scale plant models, including the one continued from DINOv3 (Table~\ref{tab:medium-scale}): mixing ImageNet-1K into the pretraining data preserves a large part of the generic visual knowledge, which is useful, for instance, to reject non-plant images submitted to identification platforms.
 
\end{document}